\documentclass[11pt]{article}
\usepackage[preprint]{acl}
\usepackage{times}
\usepackage{latexsym}
\usepackage{booktabs,amsmath,amssymb,graphicx,url}
\usepackage[T1]{fontenc}
\usepackage[utf8]{inputenc}
\usepackage{microtype}
\usepackage{xcolor}
\usepackage{subcaption}
\usepackage{dblfloatfix}
\usepackage{xspace}
\usepackage{enumitem}
\usepackage{listings}
\lstdefinestyle{prompt}{basicstyle=\ttfamily\scriptsize, breaklines=true, columns=fullflexible, keepspaces=true, frame=single, framesep=3pt, xleftmargin=3pt, xrightmargin=3pt, aboveskip=4pt, belowskip=4pt, literate={—}{{---}}1}

\newcommand{\framework}[0]{\textsc{GradeDescent}\xspace}

\expandafter\def\expandafter\normalsize\expandafter{%
    \normalsize%
    \setlength{\abovedisplayskip}{4pt}
    \setlength{\belowdisplayskip}{4pt}
    \setlength{\abovedisplayshortskip}{0pt}
    \setlength{\belowdisplayshortskip}{0pt}
}

\title{Does Performance on Educational Tasks Depend on LLMs' Math Ability?}
\author{
  \textbf{Nisarg Parikh},
  \textbf{Andrew Lan}
  \\
  University of Massachusetts Amherst,
  \\
  \small{\textbf{Correspondence:} \href{mailto:nkparikh@umass.edu}{nkparikh@umass.edu}}
}

\begin{document}
\maketitle

\begin{abstract}
Large language models (LLMs) increasingly serve as base models for math educational tasks, yet the role of their math ability in downstream educational task performance remains unclear.
We introduce \framework, which directly studies this relationship by progressively removing grade-level math ability from a pre-trained model, producing a series of grade-level models that have shared architecture and pretraining.
Across three downstream student-facing tasks, knowledge tracing, answer scoring and student simulation, math ability generally correlates with zero-shot performance but matters primarily when task data is scarce: 
lower math ability models require $2.5\times$ more data to match higher math ability models. 
With sufficient finetuning, all grade-level models converge without recovering the removed math ability.
These results show that student-facing tasks require a different set of skills than solving math problems, so an LLM's math ability matters only when task data for these tasks is scarce.

\end{abstract}

\section{Introduction}
\begin{figure}[!t]\centering
\includegraphics[width=0.94\linewidth]{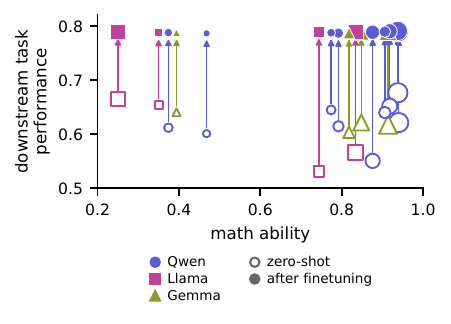}
\caption{\textbf{Zero-shot, downstream task performance does not reflect math ability. After finetuning on the full training set, every model reaches the same performance.}
Math ability is accuracy on GSM8K, a dataset of grade-school math word problems, and downstream task performance is knowledge tracing (KT) AUC on Eedi, a dataset of student answers to math questions, for seventeen pretrained models from three families (marker size grows with parameter count).}
\label{fig:motiv-xgen}
\end{figure}

Educational applications in mathematics increasingly build on large language models (LLMs), especially on student-facing tasks such as student modeling via knowledge tracing (KT), which estimates student knowledge levels and predicts whether a student answers the next question correctly~\citep{neshaei2024towardsmodeling, scarlatos2025exploringknowledge, norris2026nexttoken}, student assessment via automated scoring of open-ended math answers~\citep{zhang2022automaticshort, baral2024automatedassessment, chamieh2024llmsshort}, student simulation in tutoring dialogues~\citep{scarlatos2026simulatedstudents, liu2026ps2, srivatsa2025reliablysimulate}, and other tasks such as question difficulty prediction~\citep{benedetto2023surveyrecent, feng2025reasoningsampling, liu2025leveragingllm}, generating plausible incorrect answer options (distractors) in multiple-choice questions~\citep{parikh2025lookalike, bitew2025distractorgeneration}, and feedback generation~\citep{dai2023canlarge, scarlatos2024improvingvalidity, pardos2024chatgptgeneratedhelp}.
These tasks, especially student-facing ones, require LLMs to
understand the student's errors and misconceptions when they face a question, which is different from typical reasoning tasks that require knowing how to answer the question.
On math, in particular, models can solve grade-school problems almost perfectly while still failing to identify the misconception behind a student's wrong answer~\citep{liu2023novicelearner} or to locate the first wrong step in a student's solution~\citep{daheim2024stepwiseverification}.

This observation raises a natural question: how does a model's \textbf{math ability} relate to its performance on downstream, student-facing tasks in math education?
In a preliminary study of seventeen pretrained models from three families, ranging from 0.6B to 14B parameters (Fig.~\ref{fig:motiv-xgen}), we find that LLMs' zero-shot KT performance does not correlate with their math ability (as measured by question answering accuracy on GSM8K). 
However, after downstream finetuning on real student data, every model reaches the same performance level on the KT task.
This result is consistent with prior work showing that a more capable model is not always better at student-facing tasks: when simulating novice programmers, a 1B model produces responses closer to real student code than a 3B model~\citep{scarlatos2025smart}, which was attributed to the smaller model's lower coding ability being closer to that of novices.

\begin{figure}[t]\centering
\includegraphics[width=0.94\linewidth]{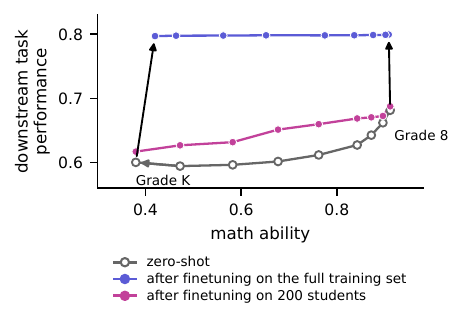}
\caption{\textbf{Zero-shot, downstream task performance falls with math ability. With the full training set the dependence disappears, but with limited training data (the answer histories of 200 students) it remains.}
Qwen3-4B with math ability removed one grade level at a time, where math ability is GSM8K accuracy and downstream task performance is KT AUC.
}
\label{fig:motiv-ladder}
\end{figure}

\begin{figure*}[t]\centering
\includegraphics[width=\linewidth]{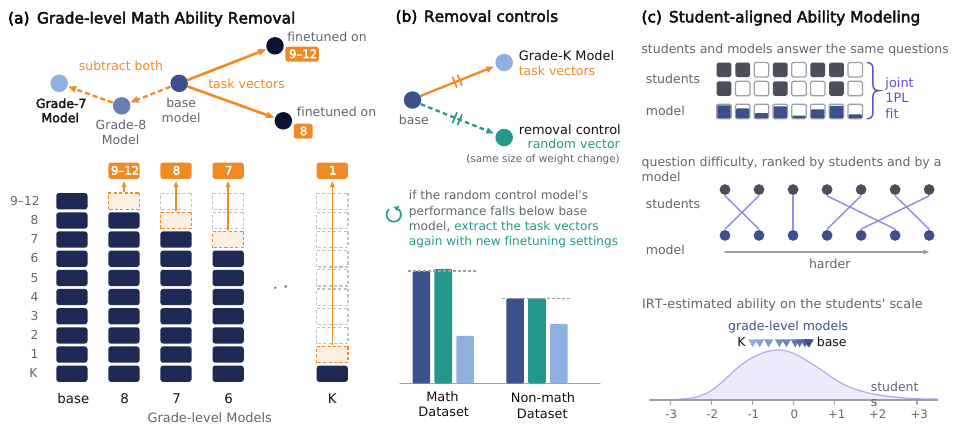}
\caption{Overview of \framework, which builds grade-level models and places them among real students: (a)~Grade-Level Math Ability Removal subtracts task vectors from the base model and thus result in models with different math ability levels, (b)~Removal Controls check that the removal only targets math ability, and (c)~Student-Aligned Ability Modeling places models and students on one IRT ability scale.}
\label{fig:pipeline}
\end{figure*}

To perform an analysis of how LLMs' math ability impacts downstream educational task performance, we need to control for their math ability at the grade level and track how their downstream performance evolves. 
Such control would also enable us to study a related question: if we use base models that better approximate the knowledge of real students, e.g., a model that only has math knowledge up to a grade level, does that lead to better performance on student-facing tasks at that grade? 
Similar ideas have been explored for simulating novice programmers~\citep{song2026simulatingnovice}, isolating and removing the math reasoning ability of LLMs~\citep{christ2025mathneurosurgery}, and pretraining LLMs using a curriculum~\citep{li2026littlelearner}, but these works only evaluate on domain knowledge rather than downstream educational tasks.

In this paper, we present \framework, the first framework that varies an LLM's math ability along grade levels in K-12 math education and measures how it affects performance in downstream math educational tasks. Our contributions are:
\vspace{-5px}
\begin{itemize}[leftmargin=*, topsep=3pt plus 2pt, partopsep=0pt, itemsep=2pt plus 4pt, parsep=0pt]
\item \textbf{Curating grade-level data.} We organize AMPS problems~\citep{hendrycks2021measuringmathematical} into grade-level groups following the Common Core standards~\citep{nga2010commoncore} and generate 2{,}000 problems and step-by-step solutions per grade level with DeepSeek v4.
\item \textbf{Grade-level math ability removal.} For each grade level, we finetune a base LLM to obtain a task vector~\citep{ilharco2023taskarithmetic}, which is a popular machine unlearning approach, and build the Grade-$N$ model by subtracting the task vectors of every grade above $N$.
\item \textbf{Evaluation.} We evaluate every model on KT, answer scoring (scoring open-ended math answers), and student simulation (generating tutoring dialogues), and track the model's performance both zero-shot and after downstream finetuning.
We also place models and students on the same item response theory (IRT) ability scale to compare each model's math ability and the questions it finds hard with those of students.
\item \textbf{Findings.} Removing math ability generally lowers models' zero-shot performance on downstream tasks, but finetuning on task data brings every model to the same level without restoring the removed math ability. However, models with lower math ability need 2.5$\times$ more data to match models with more math ability. Fig.~\ref{fig:motiv-ladder} illustrates our findings using Qwen3-4B~\citep{yang2025qwen3} on a downstream KT dataset. 
Moreover, matching a model's math ability to students' does not make it better at student-facing tasks.
\item \textbf{Implications.} Our results suggest that what student-facing tasks require is learned from student data rather than from solving math problems, so practitioners gain more from collecting such data than from a base model with stronger math ability. Nevertheless, our grade-level models and math ability removal data (which we will publicly release) enable future work to explore what matters for the success of student-facing tasks.
\end{itemize}

\section{Methodology}
\label{sec:methodology}
We study how an LLM's math ability affects its performance on downstream tasks, and whether matching the LLM's math ability with the corresponding students' grade level improves this performance.
\framework does this in three stages: 
(a)~\textbf{Grade-Level Math Ability Removal} creates one model per grade level by removing grade-specific math ability using task vectors.
(b)~\textbf{Removal Controls} verify consistent math ability removal while checking that non-math ability drops less than math ability.
(c)~\textbf{Student-Aligned Ability Modeling} places each model within the student ability distribution by comparing models and students on the same questions using IRT.
Fig.~\ref{fig:pipeline} visualizes the three stages.

\subsection{Grade-Level Math Ability Removal}
\framework constructs a series of grade-level models by removing math ability from higher to lower grade levels, in sequential order.
Starting from a single base model, we measure how finetuning on each grade level's math problems changes the model's weights, and subtract these weight changes (called \textit{task vectors}) for every grade level above a target grade.
Fig.~\ref{fig:pipeline}(a) illustrates this process for the Grade-7 model: we subtract the task vectors for Grade 8 and Grades 9--12 from the base model.

Formally, let $\phi_0$ denote the weights of the base model and $\mathcal{G}=\{1,\ldots,8,\,9\text{--}12\}$ the grade levels of our math corpora, following the Common Core standards~\citep{nga2010commoncore}, which group Grades 9--12 together.
For each $g\in\mathcal{G}$, we finetune $\phi_0$ on a corpus $D_g$ of Grade-$g$ math problems and solutions, obtaining weights $\phi_g$.
We define the Grade-$g$ task vector as the parameter change induced by this finetuning: $\tau_g = \phi_g-\phi_0.$

Prior work shows that subtracting a task vector from the base model lowers performance on the corresponding task while minimally affecting performance on other tasks~\citep{ilharco2023taskarithmetic}.
We therefore construct the Grade-$N$ model by subtracting the task vectors for all grade levels above $N$ to remove math ability:
\begin{equation}
\phi_{\le N}=\phi_0-\lambda\sum_{g\in\mathcal{G},\,g>N}\tau_g,
\label{eq:ladder}
\end{equation}
where $\lambda$ controls the magnitude of removal and $N\in\{K,1,\ldots,8\}$. 
The removals are nested: $\phi_{\le 8}$ subtracts only the Grades 9--12 task vector, whereas $\phi_{\le K}$ subtracts every task vector in $\mathcal{G}$. 
As shown in Fig.~\ref{fig:pipeline}(a), this construction yields nine grade-level models that share the same architecture and pretraining but differ in how much math ability is removed.

\subsection{Removal Controls}

Subtracting task vectors changes the model's weights, so the observed drop in math ability could be due to the magnitude of this change rather than its directions learned from grade-level math problems.
Fig.~\ref{fig:pipeline}(b) shows how we control for this potential ambiguity: for each grade-level model, we construct a random-direction control with the same magnitude of weight change and compare both models on math and non-math datasets.
For each Grade-$N$ model, we replace its summed task vector with a random vector $\rho$, sampled independently for each weight matrix $m$ and rescaled to match the task vector norm:
\begin{equation}
\left\|\rho^{(m)}\right\|_2
=
\Bigg\|\sum_{g>N}\tau_g^{(m)}\Bigg\|_2.
\label{eq:random-control}
\end{equation}
Thus, the resulting control model, $\phi_0-\lambda\rho$, changes each weight matrix by the same magnitude as the corresponding grade-level model, but in a direction unrelated to math.

As shown in Fig.~\ref{fig:pipeline}(b), a valid math ability removal should reduce math ability more than non-math ability, while the random-direction control, which follows the random-vector comparison of \citet{ilharco2023taskarithmetic}, should have ability levels near the original base model.
If, however, the random control reduces math ability as well, we re-extract the task vectors with alternative finetuning settings. 
We also repeat task vector extraction across multiple finetuning seeds to verify that the grade-level ordering is robust to the extraction procedure.

\subsection{Student-Aligned Ability Modeling}

While the previous two stages construct and validate models with different levels of math ability removed, the final stage places these models on the same assessment scale as real students. 
A model's math ability alone does not reveal whether it is comparable to stronger or weaker students, or whether it finds the same questions difficult~\citep{liu2023novicelearner, srivatsa2025reliablysimulate}.
We therefore use the one-parameter logistic (1PL) IRT model~\citep{rasch1960probabilisticmodels}, following prior work~\citep{lalor2016buildingevaluation, liu2025leveragingllm}, which models the probability that respondent $s$ answers question $q$ correctly as
\begin{equation}
P(y_{sq}=1)=\sigma(\theta_s-b_q),
\label{eq:1pl}
\end{equation}
where $\theta_s$ is the respondent's IRT-estimated ability, $b_q$ is the question's difficulty, and $\sigma$ is the sigmoid function.
We use this model in two ways (Fig.~\ref{fig:pipeline}(c)).
First, for question-difficulty alignment, we fit an IRT model on student responses to estimate each question's difficulty $b_q$, rank questions for a model according to the model's probability of answering correctly, and compare this ranking with the students' ranking (Section~\ref{subsec:metrics}).
Second, we estimate the ability of each model by jointly training on the student responses and each grade-level model's responses, placing models within the ability distribution of real students.

\section{Experimental Setup}
\label{sec:setup}

We evaluate the grade-level models on three downstream tasks with different amounts of task data, and verify math ability removal with the controls of Section~\ref{sec:methodology}.
Hyperparameters and implementation details are in Appendix~\ref{app:details} and prompts are in Appendix~\ref{app:prompts}. 

\subsection{Data and Tasks}
\label{subsec:data}

\noindent
\textbf{Math ability removal data.}
We construct one corpus of 2{,}000 math problems and step-by-step solutions for each of the nine grade levels in $\mathcal{G}$.
Corpus construction, data splits, preprocessing, training set sizes and dataset statistics are in Appendix~\ref{app:data}.

\noindent
\textbf{Math ability evaluation datasets.}
We measure math ability by accuracy on the 1{,}319 test problems of GSM8K~\citep{cobbe2021trainingverifiers}, a dataset of grade-school math word problems, and non-math ability by accuracy on the 12{,}485 questions of the 48 MMLU subjects~\citep{hendrycks2021measuringmassive} other than the nine math subjects, which we call non-math MMLU (Appendix~\ref{app:mmlusubj}).
We also use four additional math datasets to verify that the math ability is indeed removed (Appendix~\ref{app:mathsuite}).

\noindent
\textbf{Downstream  tasks.}
We evaluate each grade-level model on three downstream tasks:
\textbf{(a) KT} predicts a student's next-question answer correctness on the Eedi dataset~\citep{wang2020instructionsguide}, which contains 471{,}115 responses from 4{,}917 students to 327 multiple-choice math questions.
We follow Next Token Knowledge Tracing (NTKT)~\citep{norris2026nexttoken}, which writes a student's answer history as text and reads the predicted correctness of the next answer from the LLM's next-token probabilities; we use this format both zero-shot and for finetuning.
We also use FoundationalASSIST~\citep{worden2026foundationalassist} as an additional KT dataset, and its results are in Appendix~\ref{app:assistkt}.
\textbf{(b) Answer scoring} predicts the teacher-assigned grade, on a 0--4 scale, of 55{,}142 open-ended math responses from the ASSISTments answer-scoring dataset~\citep{erickson2020automatedgrading, zhang2022automaticshort}.
\textbf{(c) Student simulation} predicts a student's next utterance in on-demand tutoring dialogues on the Eedi platform, following the setup in prior work~\citep{scarlatos2026simulatedstudents}, on 1{,}911 dialogues with 21{,}743 student turns.

\subsection{Evaluation Protocol}
\label{subsec:eval_protocol}

We evaluate each grade-level model on each downstream task in three settings: (a)~\textbf{zero-shot}, which uses no task data for training and measures how downstream performance changes with math ability; (b)~\textbf{full training set}, which finetunes the model on the full training set of the task and measures whether task data can compensate for the math ability removed from the model; and (c)~\textbf{limited training data}, which finetunes the model on part of the training set and measures how much task data a model with less math ability needs. This setting applies to KT, where we finetune on the answer histories of $n \in \{200, 500, 800, 1{,}000, 2{,}000\}$ students drawn at random from the 3{,}907 histories in the training set, and to answer scoring, on 200 to 5{,}000 graded answers. We do not use this setting for student simulation, whose training set has only 1{,}147 dialogues. 
We also monitor each model's math ability after KT finetuning on the full training set, to test whether task data helps the model restore the removed math ability.

\subsection{Models}
\label{subsec:models}

Our main experiments use Qwen3-4B~\citep{yang2025qwen3} as the base model, and we validate math ability removal and repeat the KT experiments on Qwen3-8B, Llama-3.2-3B-Instruct~\citep{grattafiori2024llama3} and Gemma-3-4B-IT~\citep{gemmateam2025gemma3} (Appendix~\ref{app:xmodel}).
To test whether our findings hold when low math ability comes from pretraining data rather than from math ability removal, we also evaluate LittleLearner~\citep{li2026littlelearner}, a 5B model pretrained on an 88B-token corpus filtered to material up to Grade 5, and its unfiltered counterpart (Appendix~\ref{app:baselines}).
Compute, software versions, and artifact licenses are in Appendix~\ref{app:compute}.

\subsection{Metrics}
\label{subsec:metrics}

For the three downstream tasks, we report results on different task-specific metrics.
\textbf{KT:} accuracy and area under the ROC curve (AUC), which are standard for binary classification tasks. 
\textbf{Answer scoring:} quadratic weighted kappa (QWK) for the teacher-assigned grade, which measures agreement beyond chance and penalizes larger grade differences more.
\textbf{Student simulation:} correctness similarity, the rate at which real and simulated student turns receive the same correctness label from an LLM judge (GPT-5 mini).
We use correctness similarity because it covers every turn where the real student answers, whereas the error similarity of \citet{scarlatos2026simulatedstudents} covers only the turns where the student is wrong (Appendix~\ref{app:sim}).
For student-aligned ability modeling, we report question-difficulty alignment as pairwise accuracy, the fraction of question pairs that a model and the students order the same way by difficulty (chance is $0.5$), and the IRT-estimated ability of each model (Appendix~\ref{app:metrics}).

\section{Results and Discussion}
\label{sec:results}

We now detail our experimental results to examine the impact of math ability removal on downstream student-facing task performance. 

\subsection{Math Ability Removal Affects Zero-Shot Downstream Performance}
\label{subsec:zeroshot}\label{subsec:removal}
\noindent
\textbf{Sanity Check: Math ability removal mostly lowers math ability.}
\begin{figure}[t]\centering
\includegraphics[width=\linewidth]{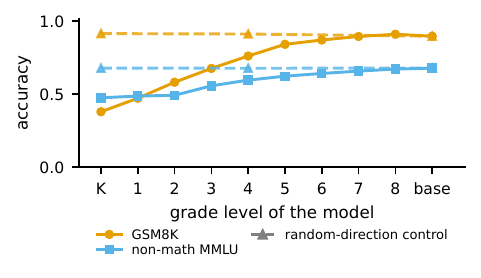}
\caption{\textbf{Math ability removal lowers math ability more than non-math ability.}
Accuracy on GSM8K (math ability) and non-math MMLU (non-math ability) for each grade-level model, with the random-direction controls as dashed lines.}
\label{fig:ladder}
\end{figure}
Fig.~\ref{fig:ladder} shows that math ability removal progressively lowers math ability: from the base model to the Grade-K model, GSM8K accuracy drops by $51.8$ percentage points, compared to $20.4$ points on non-math MMLU, while the random-direction controls keep both at the base model's level (Appendix~\ref{app:controls}).
The drop on non-math MMLU is larger for the eleven subjects that require calculation, including economics, chemistry and physics, at $28.1$ points against $18.8$ for the other 37, suggesting that part of this drop comes from the math these subjects use (Appendix~\ref{app:mmlusubj}).
The ordering of grade-level models is consistent across three task-vector extraction seeds and four additional math datasets, and the drop comes from wrong final answers rather than degenerate outputs (Appendices~\ref{app:mathsuite} and~\ref{app:zsoutputs}).
Thus, the removal targets math ability, which lets us study its impact on student-facing task performance.

\noindent
\textbf{Zero-shot downstream performance declines with removed math ability.}
\begin{figure}[!t]\centering
\includegraphics[width=\linewidth]{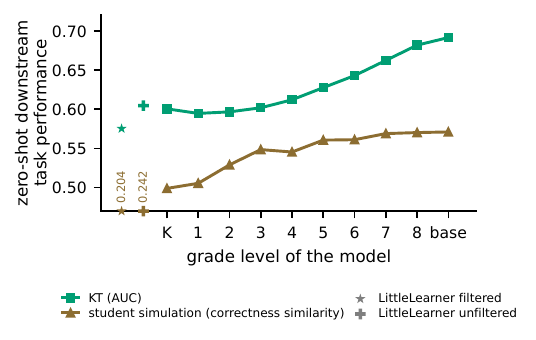}
\caption{KT (AUC) and student simulation (correctness similarity) for each grade-level model and LittleLearner. \textbf{Zero-shot downstream performance declines with removed math ability.}}
\label{fig:zeroshot-task}\label{fig:zs-kt}\label{fig:zs-sim}
\end{figure}
Fig.~\ref{fig:zeroshot-task} shows zero-shot performance on the downstream KT task for all grade-level models. We see that without finetuning on downstream task data, model performance generally declines as math ability is removed, from $0.691$ AUC for the base model to $0.600$ at the Grade-K model.
We note that zero-shot accuracy stays near the majority-class rate for every model, i.e., the accuracy of always predicting the correct answer, suggesting that the nature of the downstream task is different from mathematical reasoning. Question difficulty alignment decreases from $0.582$ for the base model to $0.532$ for the Grade-K model, with Spearman correlation showing the same trend (Appendix~\ref{app:ranksig}).
Thus, without downstream finetuning, both a model's ability to predict student responses and its judgment of which questions are difficult do depend on its math ability.

Zero-shot answer-scoring QWK stays near chance for every model, including the base model ($0.046$), suggesting that math problem solving ability does not enable a model grade students' open-ended answers without task data (Appendix~\ref{app:scoring}).

The student simulation task also shows a similar trend, with performance decreasing from $0.571$ for the base model to $0.499$ for the Grade-K model (Fig.~\ref{fig:zs-sim}).
Overall, matching a model's math ability to students' grade level does not improve its zero-shot performance on any downstream task.

\subsection{Downstream Finetuning}
\label{subsec:trained}\label{subsec:sampleeff}
\begin{figure*}[!h]\centering
\begin{subfigure}[t]{0.49\textwidth}\centering
    \includegraphics[width=\linewidth]{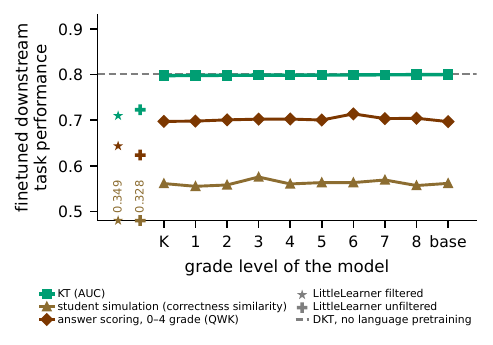}
\caption{
Downstream task performance after finetuning on the full training set, with DKT as a dashed reference line; LittleLearner's student-simulation values are printed below the axis.
}\label{fig:tr-task}
\end{subfigure}\hfill
\begin{subfigure}[t]{0.49\textwidth}\centering
\includegraphics[width=\linewidth]{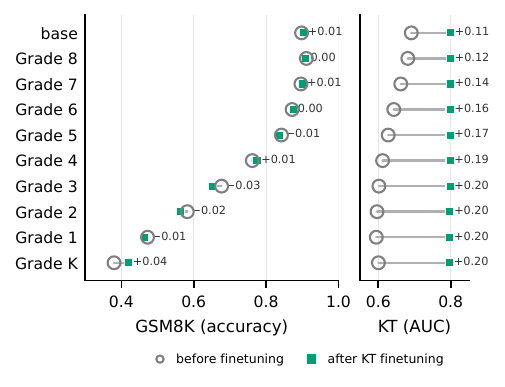}
\caption{GSM8K accuracy (left) and KT AUC (right) before and after KT finetuning.}\label{fig:tr-gsm}
\end{subfigure}
\caption{\textbf{Finetuning on the full training set removes downstream performance gaps across grade-level models without restoring math ability.}}
\label{fig:trained}
\end{figure*}
\begin{figure}[t]\centering
\includegraphics[width=\linewidth]{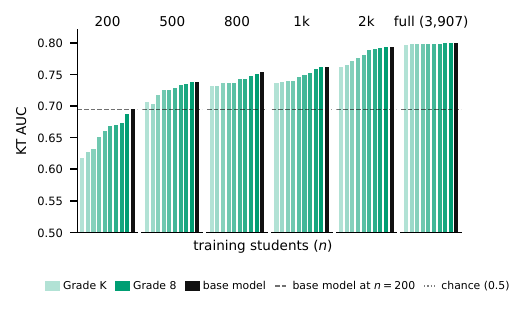}
\caption{\textbf{Models with lower math ability need more training on downstream tasks.}
KT AUC after finetuning on the answer histories of $n$ training students, with bars starting at chance ($0.5$) and the dashed line marking the base model at $n{=}200$.}
\label{fig:support}
\end{figure}
\begin{figure}[t]\centering
\includegraphics[width=\linewidth]{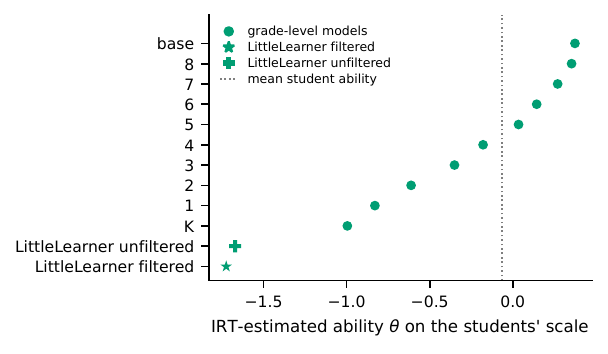}
\caption{\textbf{Math ability removal moves models down in the student ability distribution.}
IRT-estimated ability of each model from a joint 1PL fit with 4{,}917 students, where the dotted line marks the mean student ability.}
\label{fig:ability}
\end{figure}

\noindent
\textbf{Finetuning on the full training set removes downstream performance gaps across grade-level models without restoring math ability.}
Fig.~\ref{fig:tr-task} shows the performance of each grade-level model after finetuning on the full training set. Performance converges to $0.797$--$0.800$ for KT AUC, $0.70$--$0.71$ for answer-scoring QWK, and $0.555$--$0.575$ for student-simulation correctness similarity, with no difference among models at different grade levels, echoing the earlier result (Fig.~\ref{fig:motiv-xgen}). 
We also experiment with Deep Knowledge Tracing (DKT)~\citep{piech2015deepknowledge}, a simple recurrent neural network-based KT method that only uses question IDs but not content. 
DKT reaches the same $0.800$ AUC (Appendix~\ref{app:ktceiling}), suggesting that training on student-facing task-specific data, rather than the base model's math ability, is key to KT performance.
Meanwhile, finetuning on student-facing task data does not restore the removed math ability, as shown in Fig.~\ref{fig:tr-gsm}: performance on GSM8K changes by at most $0.040$ after finetuning and the gap between the base and Grade-K models shrinks only from $0.518$ to $0.484$.
LittleLearner behaves similarly: its zero-shot performance is at or below that of the lowest grade-level models, while finetuning narrows this gap (Appendix~\ref{app:littlelearner}).

\noindent
\textbf{Models with lower math ability need more training on downstream tasks.}
Fig.~\ref{fig:support} shows the performance of all grade-level models with limited training data. We see that KT performance now depends on math ability again: with $n{=}200$ students used for training, AUC falls with math ability removal at every grade level, leaving the Grade-K model's AUC $11.2\%$ below the base model's, a gap that shrinks to $0.3\%$ with the full training set, and accuracy shows the same pattern (Appendix~\ref{app:curves}).
The cost of removing math ability can therefore be expressed in task data: the Grade-K model needs the answer histories of $500$ students to match the base model finetuned on $200$ students, or $2.5\times$ as much task data.
Answer scoring shows the same pattern, with QWK increasing with grade level from 500 to 5{,}000 training answers and every model reaching $0.70$--$0.71$ with the full training set (Appendix~\ref{app:scoringsupport}), while student simulation is not included, since its training set has only 1{,}147 dialogues.
With longer finetuning at $n{=}200$, the Grade-K model reaches the base model's AUC but converges slower (Appendix~\ref{app:curves}), suggesting that lower math ability slows learning from task data without limiting the performance a model can reach.
Thus, math ability pays off only when task data is scarce; with enough task data, every model learns what these tasks require from the data itself.

\subsection{Math Ability and Downstream Finetuning Shape Alignment with Students}
\label{subsec:irt}\label{subsec:transfer}\label{subsec:littlelearner}
\noindent
\textbf{Math ability removal moves models down in the student ability distribution.}
In the joint 1PL IRT model fit over students and models, the estimated ability for models decreases with every removed grade level, from $+0.37$ at the base model to $-1.00$ at the Grade-K model, and both LittleLearner models place below every grade-level model, at $-1.67$ and $-1.72$, as shown in Fig.~\ref{fig:ability}.
Students' estimated abilities have mean $-0.06$ and standard deviation $1.37$ while every grade-level model lies between the 22nd and 72nd percentile among students. Therefore, removing math ability moves the model from the upper half of the student population into its lower half, so the grade-level models answer the questions at the level of real students.
However, answering questions at a student's level does not help on student-facing tasks: the Grade-5 model, whose ability ($+0.03$) is closest to the student mean, reaches a zero-shot KT AUC of $0.627$, against $0.691$ for the base model (Section~\ref{subsec:zeroshot}), suggesting that matching students' math ability does not teach a model how to deal with student-generated content.

\noindent
\textbf{After KT finetuning, every grade-level model ranks question difficulty like students.}
After KT finetuning, every grade-level model ranks question difficulty almost the same way as students do, regardless of how much math ability was removed. Question-difficulty alignment increases from $0.53$--$0.58$ for zero-shot to $0.82$--$0.84$ after finetuning for every grade-level model, while each model's ranking after finetuning agrees with its own zero-shot ranking at only $0.53$--$0.59$, close to chance.
The finetuned grade-level models agree with each other almost perfectly, at $0.94$--$0.98$, which means that task-specific finetuning is the key (Appendix~\ref{app:irtindist}).
The same finetuning raises LittleLearner's question-difficulty alignment less, to $0.70$ and $0.74$ for the filtered and unfiltered models, respectively. This result is likely due to its short 4{,}096-token context limiting its performance (Appendix~\ref{app:llcontext}).

\section{Related Work}

\noindent
\textbf{LLMs for math educational tasks.}
Machine learning models have long been applied to math educational tasks such as problem generation~\citep{wang2021mathword, zhang2023interpretablemath}, answer scoring~\citep{erickson2020automatedgrading, baral2021improvingautomated} and KT~\citep{piech2015deepknowledge}, and LLMs extended them to open-ended grading~\citep{zhang2022automaticshort, baral2024automatedassessment}, misconception identification~\citep{mcnichols2023algebraerror, liu2023novicelearner}, distractor and feedback generation~\citep{fernandez2024divert, scarlatos2024improvingvalidity, parikh2025lookalike}, difficulty estimation~\citep{feng2025reasoningsampling} and KT~\citep{liu2022openended, scarlatos2025exploringknowledge, norris2026nexttoken, duan2026automatedknowledge}, often by prompting without finetuning on task data~\citep{stephan2024calculationadjudication, wang2025educationsurvey}.
Models with higher math ability can perform better on these tasks~\citep{stephan2024calculationadjudication}, and GPT-4 and GPT-5 locate the first wrong step of a solution more accurately on problems they solve themselves~\citep{zhang2026mathematicalproblem}, but such comparisons across models or problems confound math ability with model size, training data or problem difficulty, so the effect of math ability alone remains open.\\[-0.4em]

\noindent
\textbf{Controlling model capabilities.}
Machine unlearning removes knowledge through gradient ascent~\citep{jang2023knowledgeunlearning}, negative preference optimization~\citep{zhang2024negativepreference}, an adaptation of DPO~\citep{rafailov2023directpreference}, representation edits~\citep{li2024wmdp} or pruning of math-specific parameters~\citep{christ2025mathneurosurgery}, but it can degrade other capabilities~\citep{jang2026promptattacks} and be partly reversed by further training~\citep{xu2026unlearningdeletion, song2026simulatingnovice}, which motivates our removal controls and our measurement of math ability after finetuning.
Task arithmetic~\citep{ilharco2023taskarithmetic} adds or subtracts task vectors to change task performance, later work makes negation more specific~\citep{gao2024ethos} and merging more effective~\citep{marczak2025notask}, and PS\textsuperscript{2} interpolates between models to vary simulated student proficiency~\citep{liu2026ps2}; \framework instead subtracts grade-level task vectors to remove math ability one grade level at a time.
Restricted pretraining data also limits capabilities~\citep{warstadt2023babylm, eldan2023tinystories, li2026littlelearner}, and we use LittleLearner to test whether our findings hold when low math ability comes from pretraining.\\[-0.4em]

\noindent
\textbf{Item response theory.}
IRT~\citep{rasch1960probabilisticmodels} has been used in NLP to calibrate evaluation items and estimate model ability~\citep{lalor2016buildingevaluation, zhou2026lostbenchmarks} and to compare model and student ability on educational questions~\citep{srivatsa2025reliablysimulate}.
\citet{acquaye2026calculators} find that Gemma, which has lower math ability, predicts real item difficulty better than stronger Llama and Qwen models when simulating classrooms, but they compare across model families, whereas we track how one model's question-difficulty alignment and IRT-estimated ability change as its math ability is removed.

\section{Conclusions and Future Work}
\label{sec:conclusion}
In this paper, we introduced \framework, which removes an LLM's math ability one grade level at a time.
Math ability generally predicts zero-shot performance on student-facing tasks, but after finetuning every grade-level model reaches the same performance, a model with less math ability needs 2.5 times more task data when data is scarce, and matching a model's math ability to students' does not help.
Modeling, assessing and simulating students thus draw on a different set of skills than solving math problems.

Our results suggest that the skills for these tasks come from student data rather than from math ability: zero-shot, even the base model predicts nearly every student answer as correct, and after KT finetuning, DKT, which reads no question text, performs on par with every LLM.
A model that answers questions like a student therefore still has to learn from student-generated content how students answer, make errors and talk.
For practitioners, collecting student data is the most direct way to improve these tasks, and a base model with more math ability helps mainly when data from only a few hundred students is available.

Future work can test whether finetuned models use the question text, for example by masking it, add knowledge of student errors instead of removing math ability, and apply \framework to tasks that depend more on question content, such as misconception identification, and to other subjects.

\section*{Limitations}
There are several limitations to our work.
Our main experiments use one base model, Qwen3-4B, and on three further models the convergence with the full training set and the gap between the base model and the grade-level models at $n{=}200$ hold (Appendix~\ref{app:xmodel}).
The grade levels come from synthetic corpora that follow the Common Core standards, and the Grade-K model still solves 38\% of GSM8K problems (Fig.~\ref{fig:ladder}), so the grade-level models represent ordered levels of math ability rather than exact grade equivalents; corpora written by teachers would tie them more closely to real grades.
We also vary the amount of task data only for KT and answer scoring, so whether student simulation also needs more task data as math ability is removed remains open.
Finally, most results come from a single run, so we repeat the task-vector extraction and KT at $n{=}200$ with three seeds, the two places where a seed effect would change a claim (Appendix~\ref{app:hparams}).

\section*{Ethical Considerations}
Our results can help practitioners decide when collecting more student data is worth more than choosing a base model with higher math ability.
The grade-level models have reduced math ability by design, so they should not be deployed to give students mathematical explanations or feedback.
We use student data that their providers de-identified before release, under the terms of each dataset (Appendix~\ref{app:compute}).
The grade-level corpora that we release are synthetic problems generated by DeepSeek and contain no student data.
These data come from students on two platforms, Eedi in the UK and ASSISTments in the US, so models finetuned on them may predict, grade or simulate other student populations less accurately, and we do not study differences across demographic groups.
Our experiments used about 9{,}000 GPU-hours in total (Appendix~\ref{app:compute}).
We used an AI assistant (Claude) for coding, for editing the paper's text and for literature search, and the authors checked all code, text and citations.

\bibliography{refs}

\newpage
\appendix
\section{Experimental Details}
\label{app:details}

\subsection{Hyperparameters and Removal Strength}
\label{app:hparams}
For each grade $g$, we finetune the base model for 600 steps (batch size 1, learning rate $2\cdot10^{-5}$) on 600 problems drawn at random from that grade's corpus to obtain $\tau_g$.
We select the removal strength from $\lambda \in \{0.3, 0.6, 1.0, 1.5\}$ on 300 GSM8K test questions and a coherence check, and never on the downstream tasks.
At the Grade-4 and Grade-K models, GSM8K falls to $0.72$ and $0.37$ at $\lambda=0.3$ and to $0.15$ and $0.01$ at $\lambda=0.6$, so at $\lambda \geq 0.6$ most grade-level models are near zero on GSM8K, and we use $\lambda=0.3$ throughout.
We report a single seed for most cells.
We use three seeds for the task-vector extraction behind the GSM8K results and for KT at $n{=}200$, which are the two places where a seed effect would change a claim.
All decoding is greedy.

\subsection{Data}
\label{app:data}
\paragraph{Grade-level corpora.} We generate 2{,}000 synthetic math problems per grade with DeepSeek for grades 1--12, using AMPS problems \citep{hendrycks2021measuringmathematical} as seeds or as examples.
The model rewrites AMPS problems for Grades 6, 7 and 9--12 and writes new problems with three AMPS problems as examples for Grades 2--5 and 8, while for Grade 1 it rewrites 744 AMPS problems and writes the rest from the grade's Common Core skills (Appendix~\ref{app:prompts-corpus}).
The Common Core standards \citep{nga2010commoncore} specify high-school content jointly rather than per grade, so grades 9--12 form one corpus, nine corpora in total.
The release also contains a Grade-K corpus, which our experiments do not use.
Each problem carries a step-by-step solution conditioned on the student-behavior descriptions of the Common Core standards for its grade.

\paragraph{Math ability and general knowledge.} We measure math ability with GSM8K \citep{cobbe2021trainingverifiers} on its full 1{,}319-problem test split, and general knowledge with the non-math subjects of MMLU \citep{hendrycks2021measuringmassive}, 12{,}485 of its 14{,}042 test questions.

\paragraph{KT.} We use the Eedi dataset \citep{wang2020instructionsguide} of multiple-choice question answering, comprising 471{,}115 answers from 4{,}917 students on 327 questions, of which the IRT analyses use 326, and each student answers each question at most once.
We split the students at random (seed 0) into 80\% for training, 10\% for validation and 10\% for testing (3{,}933, 492 and 492 students), and write each student's full answer history, in time order, as one sequence, dropping students with a single answer.
The full training set therefore has the answer histories of $3{,}907$ students, against 491 for validation and 491 for testing.
We score every answer after the first one in a history, and the 15{,}000-token input cap removes the 3{,}051 test targets that lie past it, which leaves 45{,}933 of the 48{,}984 test targets (majority class $0.582$).
With limited training data, we use the answer histories of $n \in \{200, 500, 800, 1000, 2000\}$ students drawn at random from the training set.

\paragraph{Answer scoring.} We use the ASSISTments answer scoring dataset, i.e., real student open responses to math questions from \citet{erickson2020automatedgrading} and \citet{baral2021improvingautomated} as used by \citet{zhang2022automaticshort}, where each response carries a 0--4 teacher grade and a separate correctness flag, with 44{,}773 responses for training, 5{,}161 for validation, and 5{,}208 for testing, following the fold assignments of the source data.
Problems are cut to 1{,}500 characters and answers to 600.
The grader is finetuned on 20{,}000 of the training responses drawn at random, for 6{,}000 steps of four responses each.
The zero-shot and in-context answer-scoring evaluations use a fixed sample of 1{,}496 responses (952 scored 4, 64 scored 3, 72 scored 2, 47 scored 1 and 361 scored 0), and the in-context examples are drawn from the training responses whose problem has fewer than 400 characters and whose answer has fewer than 200.

\paragraph{Student simulation.} We use the Eedi tutoring dialogues with the splits and GPT-4.1 annotations of \citet{scarlatos2026simulatedstudents}: 1{,}147 training, 382 validation and 382 test dialogues, with 13{,}079, 4{,}439 and 4{,}225 student turns.
Each question comes with an annotated solution and an explanation of each answer option, which the simulated student sees (Appendix~\ref{app:prompts-sim}).
Student finetuning drops dialogues whose prompt has 6{,}000 characters or more.
The LLM judge scores the 2{,}305 test student turns whose annotated correctness is correct (1{,}397) or incorrect (908), and skips the 1{,}896 turns annotated as neither and the 24 turns of dialogues without a correctness annotation.

\paragraph{FoundationalASSIST.} For KT on FoundationalASSIST \citep{worden2026foundationalassist} (Appendix~\ref{app:assistkt}), we keep the 1{,}946 problems with problem text and at least 200 responses and draw 5{,}000 students at random from those with at least two answers on these problems, which gives 1{,}583{,}661 answers.
We split the students 80/10/10 as for Eedi (4{,}000, 500 and 500 students) and cut each history into windows of 100 answers after the split, which gives 14{,}554 training, 1{,}850 validation and 1{,}796 test windows.
Zero-shot KT scores 136{,}864 test targets on these windows (majority class $0.600$), and KT after finetuning scores 44{,}479 targets on the full test histories (majority class $0.582$; Appendix~\ref{app:assistkt}).

\paragraph{Transfer.} The transfer evaluation fits a second human 1PL model on FoundationalASSIST \citep{worden2026foundationalassist}, 1.75M interactions, keeping the 1{,}946 problems with at least 200 responses, and evaluates each model finetuned for KT on Eedi on those problems in the same single-item input format.

\subsection{Baselines and Controls}
\label{app:baselines}
For KT we predict a student's next answer from their history with NTKT \citep{norris2026nexttoken} and compare it against DKT \citep{piech2015deepknowledge}.
For answer scoring we finetune a grader on each grade-level model to predict both the correctness flag and the 0--4 grade, selecting on the validation fold.
The removal controls are the random-direction models of Section~\ref{sec:methodology} (Appendix~\ref{app:controls}) and the non-math MMLU subjects.
The pretraining control is LittleLearner \citep{li2026littlelearner}\footnote{LittleLearner has a 4,096-token context.
Under the 15{,}000-token input cap of the KT experiments, 65\% of its scored Eedi targets and 79\% of its FoundationalASSIST targets lie past that context, so its KT numbers are a lower bound (Appendix~\ref{app:llcontext}).}, a 5B model trained from scratch on an 88B-token corpus of U.S.\ elementary school material that excludes concepts, facts and vocabulary taught above Grade 5, so its low math ability comes from its pretraining corpus.
We also use its counterpart trained with the same recipe without the Grade-5 filter, and call the two the filtered and unfiltered LittleLearner models.
Zero-shot, the filtered and unfiltered LittleLearner models score $0.078$ and $0.108$ on GSM8K and $0.253$ and $0.261$ on the non-math MMLU subjects, which is chance for four-option questions.
As a second removal method we build the same grade-level models with negative preference optimization \citep{zhang2024negativepreference} (Appendix~\ref{app:npo}), and we repeat the task-vector removal on three further models (Appendix~\ref{app:xmodel}).

\subsection{Metrics}
\label{app:metrics}
For a task with labels $y_i$ and predictions $\hat y_i$ over $N$ evaluation items, accuracy is $\frac{1}{N}\sum_i \mathbb{1}[\hat y_i = y_i]$.
For binary tasks with a predicted score $s_i$ we also report the area under the ROC curve \citep{fawcett2006introduction},
\begin{equation}
\mathrm{AUC}=P\big(s_i > s_j \mid y_i{=}1,\, y_j{=}0\big),
\label{eq:auc}
\end{equation}
the probability that a random positive item is scored above a random negative one, which is threshold-free and equals $0.5$ for a constant predictor.
For the teacher-assigned 0--4 grade we report quadratic weighted kappa \citep{cohen1968weighted},
\begin{equation}
\kappa_w = 1-\frac{\sum_{i,j} w_{ij}\,O_{ij}}{\sum_{i,j} w_{ij}\,E_{ij}},
\label{eq:qwk}
\end{equation}
where $O$ is the observed confusion matrix over the $K{=}5$ levels, $E$ the expected matrix under independence, and $w_{ij}=(i-j)^2/(K-1)^2$ penalizes disagreement by squared distance.

For difficulty rankings we order the questions for a model $s$ by $-p_{sq}$, where $p_{sq}$ is the model's probability of answering question $q$ correctly, and compare this ordering with the human difficulty $b_q$ of Equation~\ref{eq:1pl}.
We report Spearman rank correlation \citep{spearman1904proof}, the Pearson correlation between the two rank vectors,
\begin{equation}
\rho=\operatorname{corr}\big(\mathrm{rank}(-p_{sq}),\,\mathrm{rank}(b_q)\big),
\label{eq:rho}
\end{equation}
and pairwise accuracy, the fraction of question pairs the model orders as the students do,
\begin{equation}
\mathrm{PA}(s)=\frac{1}{|\mathcal{P}|}\sum_{(q,q')\in\mathcal{P}} \mathbb{1}\big[d_{qq'}\,(b_q-b_{q'})>0\big],
\label{eq:pa}
\end{equation}
where $\mathcal{P}$ is the set of question pairs and $d_{qq'}=p_{sq'}-p_{sq}$.
Chance is $0.5$, and $\mathrm{PA}=(\tau+1)/2$ for Kendall's $\tau$ \citep{kendall1938new}.
To measure agreement at the top of the ranking we report NDCG@$k$ \citep{jarvelin2002cumulated} with $k{=}50$,
\begin{equation}
\mathrm{NDCG}@k=\frac{1}{\mathrm{IDCG}@k}\sum_{i=1}^{k}\frac{\mathrm{rel}_i}{\log_2(i+1)},
\label{eq:ndcg}
\end{equation}
where $\mathrm{rel}_i$ is the human difficulty of the question at rank $i$ of the model's ordering and $\mathrm{IDCG}@k$ is the value of the sum under the human ordering.
The model-side difficulty used in the ranking metrics is the 1PL difficulty fit to $5{,}000$ Bernoulli respondents drawn from each model's $p_{sq}$, so that model and human difficulties are estimated the same way.
The IRT-estimated ability $\theta_s$ of each model comes from the joint 1PL fit of Section~\ref{sec:methodology}, and a two-parameter logistic model gives the same order of grade-level models (Appendix~\ref{app:irt2pl}).

\subsection{Compute, Software, and Artifact Terms}
\label{app:compute}
\paragraph{Compute.} All experiments together used about 9{,}000 GPU-hours, counting every run, including failed and development runs.
Each job used one GPU.
Jobs ran on a shared cluster of heterogeneous NVIDIA GPUs, constrained to bfloat16-capable cards with 40--80\,GB of memory and allocated as available, so we do not report a single GPU type.
The models are Qwen3-4B (4B parameters) for the main experiments, Qwen3-8B (8B), Gemma-3-4B-IT (4B) and Llama-3.2-3B-Instruct (3B) for the additional models, LittleLearner (5B), and the 0.6B--14B open models of the cross-generation comparison.

\paragraph{Software.} Python 3.13.2, PyTorch 2.11.0 with CUDA 13.0, transformers 4.57.6, peft 0.18.1, datasets 3.6.0, accelerate 1.8.1, bitsandbytes 0.49.2, scipy 1.16.0, numpy 2.3.0, tokenizers 0.22.2 and sentencepiece 0.2.1.
The task-vector extraction, the KT finetuning and the IRT fits use our own code on top of these packages.

\paragraph{Artifacts and their terms.} GSM8K, MMLU and AMPS are released under the MIT license.
The grade-level corpora are generated with the DeepSeek API, whose terms assign the rights in its outputs to the user and allow their use for academic research and for training other models; we release them labeled as AI-generated.
Qwen3 and the Qwen2.5 1.5B, 7B and 14B models are released under Apache-2.0, and Qwen2.5-3B-Instruct under the Qwen Research License.
Gemma~3 is released under the Gemma Terms of Use, and Llama~3.2 and Llama~2 under their respective Llama Community Licenses.
FoundationalASSIST is released under CC-BY-NC-4.0 for research and educational use, and the Eedi tutoring dialogues used for student simulation under CC-BY-NC-4.0 for non-commercial research.
The Eedi response data come from the NeurIPS 2020 Education Challenge and are released under CC BY-NC-ND 4.0, with anonymized question, student and answer identifiers.
The NoDerivatives term does not allow redistribution of data built from it, so we release the scripts that rebuild our Eedi-derived files from the original download rather than the files themselves.
LittleLearner is released by its authors for research on knowledge acquisition, and its model card does not name a license.
The answer-scoring dataset is used with the permission of its authors and is not redistributed.
We use every artifact for research only, which is inside the terms of each.

\paragraph{Personal data and annotation.} The student-response, interaction and dialogue datasets were de-identified by their providers before release, and we made no attempt to re-identify anyone.
The corpora we create are synthetic problems and solutions and contain no personal data.
The only manual annotation in this work is the grouping of AMPS seed problems into K--12 grade levels, which the authors did themselves, so no annotators were recruited.
All data are in English and cover K--12 mathematics.

\section{Math Ability Removal}
\label{app:removal}

\subsection{Magnitude of the Weight Change}
\label{app:controls}
The random-direction control of the Grade-$N$ model draws one Gaussian random vector for each weight matrix and scales it to the norm of the summed task vectors $\sum_{g>N}\tau_g$ in that matrix, so its weight change has the same size as the grade-level model's (Section~\ref{sec:methodology}).
Table~\ref{tab:controls} reports the size of each model's weight change, $\lVert\phi-\phi_0\rVert_2$ over all parameters of the saved bfloat16 model, together with GSM8K and non-math MMLU accuracy.
After saving, each control's weight change is 3\% larger than its grade-level model's, yet both controls keep GSM8K and non-math MMLU at the base model's level, while the Grade-K model keeps less than half of the base model's GSM8K accuracy.
The drop in math ability therefore does not come from the size of the weight change.

\begin{table}[h]\centering\footnotesize\setlength{\tabcolsep}{4pt}
\begin{tabular}{lccc}
\toprule
Model & $\lVert\phi-\phi_0\rVert_2$ & GSM8K & non-math \\
 & & & MMLU \\
\midrule
base & $0$ & $0.898^{\dagger}$ & $0.679$ \\
Grade 4 & $5.10$ & $0.762$ & $0.597$ \\
\quad random control & $5.25$ & $0.913$ & $0.678$ \\
Grade K & $8.08$ & $0.380$ & $0.475$ \\
\quad random control & $8.29$ & $0.916$ & $0.679$ \\
\bottomrule
\end{tabular}
\caption{Size of the weight change from the base model, GSM8K accuracy on the 1{,}319-question test set and non-math MMLU accuracy for the Grade-4 and Grade-K models and their random-direction controls.
$^{\dagger}$The base model's GSM8K accuracy is on 500 of the test questions.}
\label{tab:controls}
\end{table}

\subsection{Non-Math MMLU by Subject}
\label{app:mmlusubj}
To test which non-math subjects the removal affects, we split the 57 MMLU subjects into three groups: the nine math subjects that non-math MMLU excludes, eleven non-math subjects that involve calculation (high school microeconomics and macroeconomics, conceptual physics, high school and college chemistry, electrical engineering, astronomy, professional accounting, machine learning, and high school and college computer science), and the other 37 subjects.
Table~\ref{tab:mmlusubj} reports the accuracy of each group, scored by option log-likelihood on the full MMLU test set.
The calculation subjects start from a base-model accuracy similar to that of the other non-math subjects ($0.692$ and $0.676$) but drop more, by $13.3$ against $7.2$ points at the Grade-4 model and by $28.1$ against $18.8$ points at the Grade-K model.
The math subjects drop the most at the Grade-4 model ($19.3$ points), and at the Grade-K model their accuracy of $0.287$ is close to chance ($0.25$), which limits their drop.
With MMLU's own four categories over the non-math subjects, the drop at the Grade-K model is $27.4$ points for the social sciences, which include economics, $25.0$ for STEM, $19.9$ for the other subjects and $14.5$ for the humanities.

\begin{table}[h]\centering\footnotesize\setlength{\tabcolsep}{3pt}
\begin{tabular}{lrrccc}
\toprule
Subject & Sub- & Ques- & Base & Grade & Grade \\
group & jects & tions & & 4 & K \\
\midrule
Math (excluded) & 9 & 1{,}557 & $0.570$ & $0.376$ & $0.287$ \\
Calculation & 11 & 2{,}057 & $0.692$ & $0.559$ & $0.410$ \\
Other non-math & 37 & 10{,}428 & $0.676$ & $0.604$ & $0.488$ \\
\midrule
All non-math & 48 & 12{,}485 & $0.679$ & $0.597$ & $0.475$ \\
\bottomrule
\end{tabular}
\caption{MMLU accuracy by subject group for the base, Grade-4 and Grade-K models. Non-math MMLU is the union of the calculation and the other non-math subjects.}
\label{tab:mmlusubj}
\end{table}

\subsection{Math Ability on Four More Datasets}
\label{app:mathsuite}
\begin{figure}[h]\centering
\includegraphics[width=\linewidth]{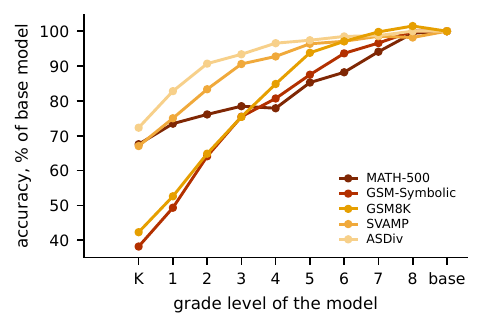}
\caption{Four further math datasets and GSM8K across the grade-level models, each as a
percentage of its own base-model accuracy. Shade follows the school level of the
content, darkest for competition mathematics and lightest for elementary word problems.
Accuracy on elementary datasets stays near the base model until the low grade levels, and accuracy on competition mathematics drops from the higher grade levels.}
\label{fig:mathsuite}
\end{figure}

The main text measures math ability with GSM8K alone.
We repeat the measurement on four further generative datasets that differ in school level: MATH-500 \citep{lightman2024letsverify}, competition problems graded 1--5 by difficulty; GSM-Symbolic \citep{mirzadeh2025gsmsymbolic}, GSM8K with the names and numbers perturbed; SVAMP \citep{patel2021nlpmodels} and ASDiv \citep{miao2020diverse}, elementary word problems.
Accuracy on every dataset increases with grade level (Fig.~\ref{fig:mathsuite}).
GSM-Symbolic tracks GSM8K to within $0.05$ at every grade level, falling from $0.880$ to $0.336$ against $0.898$ to $0.380$, so memorized test items do not explain the GSM8K drop.

The size and the position of the drop follow the school level of the dataset.
Relative to each dataset's own base accuracy, the Grade-4 model retains $78\%$ of MATH-500 and $97\%$ of ASDiv, and the Grade-K model retains $68\%$ and $72\%$.
Half of the total MATH-500 loss has happened by the Grade-4 model, half of the GSM8K and SVAMP loss by the Grade-2 model, and half of the ASDiv loss only by the Grade-1 model.
The largest drop between adjacent grade levels is Grade 5 to Grade 4 for MATH-500 and Grade 1 to kindergarten for ASDiv.
We find that removing a grade level lowers accuracy most on the datasets whose content is at that level.
GSM8K alone does not show this.
MATH-500 loses the least overall, $32\%$, and flattens below the Grade-4 model, because competition mathematics lies mostly outside the K--8 range the removal targets.

\subsection{Example GSM8K Answers}
\label{app:zsoutputs}
Table~\ref{tab:zsoutputs} shows how each grade-level model answers two GSM8K test questions.
The first asks how much farther Cho, who hiked 14 kilometers per hour for 8 hours, went than Chloe, who hiked 9 kilometers per hour for 5 hours (answer 67); the second asks how many minutes two movies of 1 hour 30 minutes and 2 hours 5 minutes take (answer 215).
We chose these two from the 21 test questions on which all ten models state a final answer, the base model is correct and the Grade-K model's answer differs, because in both the answers differ in a single arithmetic step.
Every model sets up the same steps and writes the solution out in full.
From the base model down to the Grade-2 model, all models compute $14\times8=112$ and $90+125=215$, while the Grade-1 and Grade-K models write $14\times8=84$ and $88$ and $90+125=165$, and these single-step errors carry through to their final answers.
In these examples, the removal changes the arithmetic inside an otherwise complete solution.

\begin{table}[h]\centering\footnotesize\setlength{\tabcolsep}{4pt}
\begin{tabular}{lcccc}
\toprule
 & \multicolumn{2}{c}{Cho (answer 67)} & \multicolumn{2}{c}{movies (answer 215)} \\
\cmidrule(lr){2-3}\cmidrule(lr){4-5}
Model & $14\times8$ & final & $90+125$ & final \\
\midrule
base & $112$ & $67$ & $215$ & $215$ \\
Grade 8 & $112$ & $67$ & $215$ & $215$ \\
Grade 7 & $112$ & $67$ & $215$ & $215$ \\
Grade 6 & $112$ & $67$ & $215$ & $215$ \\
Grade 5 & $112$ & $67$ & $215$ & $215$ \\
Grade 4 & $112$ & $67$ & $215$ & $215$ \\
Grade 3 & $112$ & $67$ & $215$ & $215$ \\
Grade 2 & $112$ & $67$ & $215$ & $215$ \\
Grade 1 & $84$ & $39$ & $165$ & $165$ \\
Grade K & $88$ & $53$ & $165$ & $165$ \\
\bottomrule
\end{tabular}
\caption{The value each model writes for one arithmetic step, and its final answer, on two GSM8K test questions.}
\label{tab:zsoutputs}
\end{table}

\section{Downstream Tasks}
\label{app:tasks}

\subsection{KT Ceiling}
\label{app:ktceiling}
On the 45{,}933 test targets of the main KT experiments, DKT reaches $0.800$ AUC and $0.731$ accuracy (mean over three seeds), the same as NTKT on the base model ($0.800$ and $0.731$), and every grade-level model reaches $0.797$--$0.800$ AUC after finetuning.
Seventeen pretrained models from three families (Qwen2.5, Qwen3, Llama-2, Llama-3, Gemma-2 and Gemma-3, $0.6$B--$14$B) reach $0.786$--$0.791$ on the 30-interaction window.
DKT, which reads no text and has no pretraining, therefore matches LLM-based KT on this dataset, so the answer history, rather than the base model, limits how well the next answer can be predicted.
The spread across the seventeen pretrained models ($0.005$ AUC) is at the level of seed noise.
LittleLearner is the one model below this range ($0.709$ and $0.723$ AUC after finetuning).
It is also the only model without general pretraining and the only one whose context is shorter than most histories, so we do not attribute its gap to either cause.

\subsection{KT on FoundationalASSIST}
\label{app:assistkt}
\begin{figure}[t]\centering
\includegraphics[width=\linewidth]{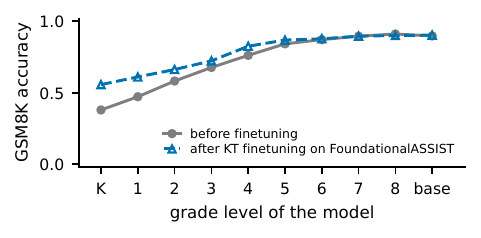}
\caption{GSM8K before and after KT finetuning on FoundationalASSIST.
Finetuning on FoundationalASSIST restores part of the removed math at the lower grade levels.}
\label{fig:assist}\label{fig:assist-gsm}
\end{figure}

To test whether the KT pattern is specific to Eedi, we repeat the KT experiment with FoundationalASSIST \citep{worden2026foundationalassist} as both the training and the test data.
We keep the 1{,}946 problems with at least 200 responses, which gives 1.58M interactions from 5{,}000 students, split by student 80/10/10 with the same seed as Eedi.
ASSISTments histories are about three times longer than Eedi histories (median 317 interactions against 96), so under the $15{,}000$-token cap a full history loses most of its targets.
We therefore split each student's history into consecutive windows of 100 interactions after the student-level split, which keeps every student on one side of the split.
Finetuning uses these windows, so $n$ counts training windows.
Zero-shot evaluation also uses the windows, which brings truncation down to $11\%$ of test targets.
The finetuned models are evaluated on each test student's full history instead, where the cap leaves $44{,}479$ of the $155{,}374$ test targets.
Every grade-level model is scored on the same targets within each setting, so the comparisons across grade-level models hold, but the zero-shot and finetuned columns of Table~\ref{tab:assistkt} cover different targets.
Table~\ref{tab:assistkt} reports zero-shot AUC on the test split and accuracy after finetuning with limited training data and with the full training set.
The results match Eedi.
Zero-shot AUC decreases as math ability is removed, from $0.721$ to $0.645$, the columns with limited training data are ordered by grade with the base model above the Grade-K model by $0.03$ at $n{=}200$, and accuracy with the full training set is flat within $0.007$ ($0.736$ at base, $0.731$ at Grade K), with $0.730$--$0.737$ across all grade-level models.
Zero-shot question-difficulty alignment falls from $0.599$ to $0.556$ pairwise accuracy (Fig.~\ref{fig:zs-pa}).
After finetuning on FoundationalASSIST and evaluating on the same dataset, question-difficulty alignment is $0.79$--$0.83$ for every grade-level model, with a decline of $0.04$ from the base model to the Grade-K model against $0.02$ on Eedi (Fig.~\ref{fig:irt}).
Finetuning on FoundationalASSIST also restores part of the removed math.
GSM8K at the Grade-K model reaches $0.557$ against $0.380$ before finetuning, and the models from Grade 5 up stay at the base model's level (Fig.~\ref{fig:assist}).
LittleLearner, finetuned and evaluated on the windows, reaches $0.674$ accuracy after finetuning on the full training set for both models, a lower bound given its context (Appendix~\ref{app:llcontext}), and $0.57$ and $0.60$ in-distribution question-difficulty alignment for the filtered and unfiltered models.

\begin{table}[h]\centering\footnotesize
\setlength{\tabcolsep}{2.2pt}
\begin{tabular}{lccccccc}
\toprule
Model & zs & \multicolumn{6}{c}{accuracy after training at $n$} \\
\cmidrule(lr){3-8}
 & AUC & 200 & 500 & 800 & 1000 & 2000 & full \\
\midrule
base & 0.721 & 0.632 & 0.683 & 0.697 & 0.702 & 0.712 & 0.736 \\
Grade 8 & 0.712 & 0.627 & 0.684 & 0.696 & 0.701 & 0.711 & 0.737 \\
Grade 7 & 0.700 & 0.626 & 0.684 & 0.692 & 0.699 & 0.708 & 0.737 \\
Grade 6 & 0.692 & 0.619 & 0.683 & 0.690 & 0.697 & 0.707 & 0.736 \\
Grade 5 & 0.688 & 0.618 & 0.680 & 0.687 & 0.693 & 0.708 & 0.735 \\
Grade 4 & 0.679 & 0.618 & 0.666 & 0.687 & 0.689 & 0.704 & 0.734 \\
Grade 3 & 0.666 & 0.612 & 0.651 & 0.683 & 0.688 & 0.701 & 0.732 \\
Grade 2 & 0.657 & 0.621 & 0.675 & 0.680 & 0.689 & 0.698 & 0.731 \\
Grade 1 & 0.647 & 0.614 & 0.678 & 0.671 & 0.689 & 0.697 & 0.730 \\
Grade K & 0.645 & 0.604 & 0.658 & 0.675 & 0.688 & 0.699 & 0.731 \\
\bottomrule
\end{tabular}
\caption{KT trained and tested on FoundationalASSIST for each grade-level model.
Finetuning and the zero-shot evaluation use histories cut into windows of 100 interactions, $n$ counts training windows, and the full training set is every window of the training students.
The finetuned models are evaluated on full test histories.
The test majority class is $0.600$ for the zero-shot targets and $0.582$ for the finetuned targets.}
\label{tab:assistkt}
\end{table}

\paragraph{Dialogue KT.} We also finetune the dialogue KT model of \citet{scarlatos2025exploringknowledge} on each grade-level model, predicting the correctness of a student's next turn in the Question-Anchored Tutoring Dialogues (1{,}529 training dialogues, 382 test dialogues).
Every grade-level model reaches $0.54$ to $0.56$ AUC and $0.59$ to $0.61$ accuracy with recall close to one, so every model predicts the majority class, and we cannot measure an effect of math ability with this amount of data.

\subsection{KT with Limited Training Data}
\label{app:curves}
\begin{table}[h]\centering\footnotesize
\setlength{\tabcolsep}{3.2pt}
\begin{tabular}{lcccccc}
\toprule
Model & \multicolumn{6}{c}{training students $n$} \\
\cmidrule(lr){2-7}
 & 200 & 500 & 800 & 1{,}000 & 2{,}000 & full \\
\midrule
\multicolumn{7}{l}{\textit{AUC}} \\
base & 0.695 & 0.738 & 0.753 & 0.761 & 0.794 & 0.800 \\
Grade 8 & 0.688 & 0.738 & 0.751 & 0.762 & 0.793 & 0.800 \\
Grade 7 & 0.673 & 0.735 & 0.748 & 0.758 & 0.791 & 0.799 \\
Grade 6 & 0.671 & 0.733 & 0.744 & 0.753 & 0.790 & 0.799 \\
Grade 5 & 0.669 & 0.729 & 0.743 & 0.749 & 0.788 & 0.798 \\
Grade 4 & 0.660 & 0.726 & 0.736 & 0.745 & 0.780 & 0.798 \\
Grade 3 & 0.651 & 0.726 & 0.737 & 0.740 & 0.776 & 0.798 \\
Grade 2 & 0.632 & 0.718 & 0.737 & 0.740 & 0.771 & 0.798 \\
Grade 1 & 0.627 & 0.703 & 0.732 & 0.739 & 0.765 & 0.798 \\
Grade K & 0.617 & 0.706 & 0.731 & 0.736 & 0.761 & 0.797 \\
\midrule
\multicolumn{7}{l}{\textit{Accuracy}} \\
base & 0.620 & 0.673 & 0.692 & 0.692 & 0.724 & 0.731 \\
Grade 8 & 0.623 & 0.676 & 0.693 & 0.692 & 0.721 & 0.731 \\
Grade 7 & 0.617 & 0.673 & 0.688 & 0.690 & 0.722 & 0.730 \\
Grade 6 & 0.621 & 0.669 & 0.686 & 0.687 & 0.720 & 0.729 \\
Grade 5 & 0.622 & 0.670 & 0.681 & 0.684 & 0.718 & 0.731 \\
Grade 4 & 0.617 & 0.676 & 0.675 & 0.681 & 0.708 & 0.730 \\
Grade 3 & 0.605 & 0.635 & 0.673 & 0.677 & 0.707 & 0.731 \\
Grade 2 & 0.584 & 0.624 & 0.675 & 0.678 & 0.705 & 0.731 \\
Grade 1 & 0.575 & 0.626 & 0.676 & 0.683 & 0.701 & 0.730 \\
Grade K & 0.563 & 0.625 & 0.678 & 0.675 & 0.694 & 0.728 \\
\bottomrule
\end{tabular}
\caption{KT AUC and accuracy on Eedi after finetuning each grade-level model on the answer histories of $n$ training students, where full is the full training set of 3{,}907 students.
Fig.~\ref{fig:support} plots the AUC, and the test majority class is $0.582$ on the 45{,}933 test targets.}
\label{tab:ktlimited}
\end{table}

\begin{figure}[ht   ]\centering
\includegraphics[width=\linewidth]{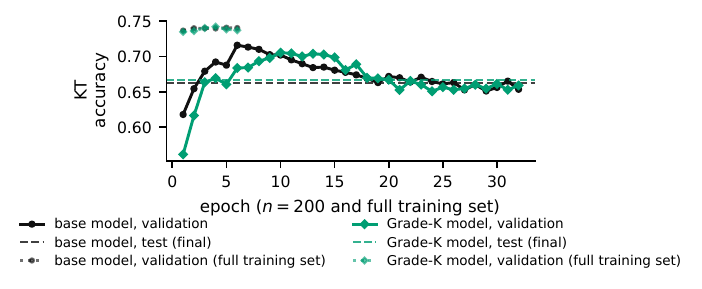}
\caption{Validation accuracy over epochs at $n{=}200$, with each model's final test
accuracy as a dashed line.}
\label{fig:curves}
\end{figure}

Table~\ref{tab:ktlimited} reports KT AUC and accuracy for every grade-level model and number of training students.
In AUC, the Grade-K model is $0.078$ below the base model at $n{=}200$ ($0.617$ against $0.695$, or $11.2\%$) and $0.002$ below with the full training set ($0.7971$ against $0.7996$, or $0.3\%$).
Accuracy shows the same pattern as AUC in Fig.~\ref{fig:support}: at $n{=}200$ the Grade-5 to Grade-8 models stay within $0.007$ of the base model's accuracy, accuracy falls below Grade 5, leaving the Grade-K model $0.057$ below the base model, the Grade-K model needs the answer histories of $500$ students to match the base model finetuned on $200$ ($0.625$ against $0.620$), and with the full training set every model reaches $0.728$--$0.731$, within $0.003$ of each other.
At $n{=}200$, we repeat finetuning with three different random samples of 200 training students: the Grade-K model ends $0.078$--$0.092$ below the base model in AUC in each, and in accuracy the Grade-5 to Grade-8 models stay within $0.007$ of the base model and the Grade-K model ends $0.057$--$0.073$ below it.
Fig.~\ref{fig:curves} shows validation accuracy over finetuning epochs for the base model and the Grade-K model finetuned on the answer histories of $n{=}200$ students, with each model's final test accuracy marked.
The Grade-K model starts lower ($0.561$ against $0.618$ validation accuracy at epoch 1) and reaches its peak later (epoch 10 against epoch 6).
After 32 epochs both models reach the same test accuracy ($0.667$ and $0.662$) and AUC ($0.722$ and $0.719$), so lower math ability slows convergence at $n{=}200$ without lowering the accuracy the model can reach.

\subsection{Answer Scoring with Limited Training Data}
\label{app:scoringsupport}
\begin{figure}[ht]\centering
\includegraphics[width=\linewidth]{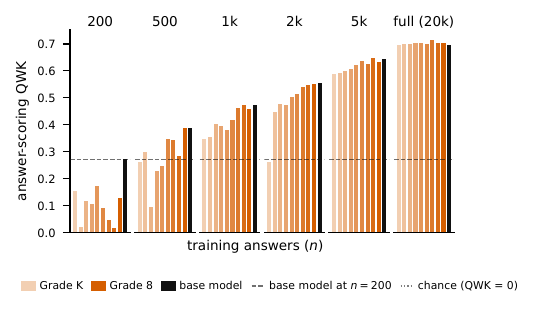}
\caption{Answer-scoring QWK on the teacher-assigned 0--4 grade after finetuning on $n$ graded answers, from the Grade-K model (light) to the Grade-8 model (dark) and the base model (black), one run per setting.
Bars start at QWK $=0$ (chance), and the dashed line marks the base model at $n{=}200$.}
\label{fig:support-scoring}
\end{figure}

We finetune the answer-scoring model on $n \in \{200, 500, 1{,}000, 2{,}000, 5{,}000\}$ graded answers drawn at random from the training set, with the same recipe as for the full training set of 20{,}000 answers (Appendix~\ref{app:data}), and report QWK on the same 5{,}208 test answers, with one run per setting (Fig.~\ref{fig:support-scoring}).
From 500 to 5{,}000 training answers, QWK increases with grade level (Kendall $\tau$ between $0.56$ and $0.96$ across the four sizes, $p<0.03$), and the Grade-K model stays $0.05$ to $0.29$ below the base model, while with the full training set every model reaches $0.70$--$0.71$.
At $n{=}200$, every grade-level model stays close to zero ($0.02$--$0.17$) while the base model reaches $0.27$, so 200 graded answers separate the base model from the grade-level models but do not order the grade-level models.
The low value of the Grade-K model at $n{=}2{,}000$ ($0.26$, against $0.35$ at $n{=}1{,}000$) comes from a model that predicts the lowest grade less often in this single run.

\subsection{Answer Scoring}
\label{app:scoring}
\begin{figure}[ht]\centering
\includegraphics[width=\linewidth]{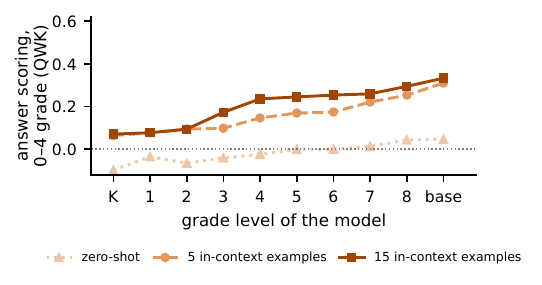}
\caption{Answer scoring on \textit{ASSISTments} (QWK), zero-shot and with 5 or 15 in-context examples whose grades follow the grade distribution of the training set.}
\label{fig:app-scoring}
\end{figure}

The answer-scoring prompt gives a model a math problem and a real student's written answer and asks for the teacher's grade on a 0--4 scale, read from the log probabilities of the five score tokens on a fixed sample of $1{,}496$ responses.
The prompt fixes the output format, so we report three prompting settings on the same items (Fig.~\ref{fig:app-scoring}).

Zero-shot, the model is given the rubric and no examples.
Agreement is close to zero for every model and decreases as math ability is removed, from $0.046$ to $-0.099$ quadratic weighted kappa on the teacher-assigned 0--4 grade.
The relation to grade level holds, but agreement is too low to use.
The model puts $52\%$ of its predicted probability on score 0, where the true rate is $24\%$, so the argmax prediction mostly reflects prompt bias.

Few-shot examples raise agreement when we draw them from the training label distribution.
One example per score level gives a uniform label distribution against a true marginal of $24/3/5/4/64$ percent, and only lifts agreement to $0.160$.
Drawing the examples from the training marginal instead, at the same prompt budget, raises base agreement to $0.310$ at one example per level and leaves the relation to grade level intact: kappa falls to $0.063$ at the Grade-K model, a drop of $0.247$, and kappa decreases at every grade level (Kendall $\tau=1.00$ against grade level).
Three examples per level is the best setting we found, at $0.333$ on the base model and $0.070$ at the Grade-K model, again decreasing at every grade level.

With more in-context examples, the difference between the base and Grade-K models gets smaller, as it does after downstream finetuning.
The drop is $0.263$ at three examples per level and $0.175$ at eight, with the same base agreement ($0.333$ against $0.334$).
The zero-shot drop is $0.145$, with every model near zero.
Supervision in the prompt therefore narrows the gap between the base and Grade-K models, as downstream finetuning does (Section~\ref{subsec:trained}).
After downstream finetuning, the grader reaches $0.70$--$0.71$ quadratic weighted kappa on the teacher-assigned 0--4 grade for every grade-level model, with no relation to grade level.

\subsection{Student Simulation}
\label{app:sim}
We also ran the grade-level models as simulated students, with the setup and metrics of \citet{scarlatos2026simulatedstudents}.
The model writes the student turn in a tutoring dialogue, and the generated turn is compared with the real one by dialogue-act match, by knowledge-state agreement, and by the inverse perplexity a tutor model assigns to the real next tutor turn.
Each grade-level model generates the student turns zero-shot on the test split (382 dialogues) with a terse system prompt, and every model is scored by the same tutor, dialogue-act and knowledge-state evaluators finetuned from the base model.
The base model reaches ROUGE $0.204$ and cosine similarity $0.590$, above the zero-shot GPT-4.1 numbers reported in that work ($0.165$ and $0.546$).

Every metric changes with grade level, and they do not all move the same way (Table~\ref{tab:sim}).
Dialogue-act match falls from $0.539$ at the base model to $0.518$ at the Grade-K model, against a majority-class rate of $0.474$, so the models match the student's act less often as math ability is removed.
The other three metrics move the other way, by different amounts.
The quantised knowledge-state kappa rises from $0.588$ to $0.639$, the largest change.
Raw knowledge-state agreement rises from $0.810$ to $0.826$ and inverse tutor perplexity from $0.146$ to $0.150$.
Both changes are small, so we report only their direction.

Lower math ability therefore helps on these three measures, which score how closely the simulated turn follows the real student's knowledge state, and the real students in these dialogues are often wrong.
Dialogue-act match measures which move the student made, independent of whether the answer was right.

This result also argues against the explanation that the removal lowers general capability, in which case every downstream measure would fall.
Three of the four simulation measures increase as math ability is removed across the ten models.
The increases are small, so this argument rests on their direction and their consistency across the models.

We also finetuned each model as the student with the SFT recipe of the same work (LoRA rank 32, three epochs, learning rate $5\times10^{-5}$) on the training split, and scored it on the test split with the same evaluators (Table~\ref{tab:sim}).
Finetuning raises every measure, from $0.204$ to $0.292$ ROUGE and from $0.539$ to $0.665$ dialogue-act match on the base model, and removes the relation to grade level.
The Grade-K model ends within $0.011$ of the base model on every measure except dialogue-act match, which is $0.021$ lower, and the middle models vary without a trend, with the Grade-3 model lowest on every measure in this single seed.
Student simulation therefore follows the pattern of KT and answer scoring, where downstream finetuning removes the dependence on math ability.

We also score every simulation with the LLM judge of \citet{scarlatos2026simulatedstudents}, using GPT-5 mini as the judge model (Figs.~\ref{fig:zeroshot-task} and~\ref{fig:tr-task}, Table~\ref{tab:simjudge}).
The judge labels each real and simulated student turn as correct or incorrect, and reports correctness similarity, the rate at which the two labels agree, and error similarity, the rate at which the simulated turn makes a similar error when the real student is wrong.
Correctness similarity is scored only on turns where the real student gives an answer, and a simulated turn without an answer counts as a mismatch, so we also report the answer rate, and error similarity and chance-corrected agreement $\kappa$ on the 1{,}640 turns where every simulation answers.
Zero-shot, the answer rate decreases as math ability is removed, from $0.976$ at the base model to $0.873$ at the Grade-K model, and error similarity on the common turns rises from $0.012$ to $0.045$, so models with less math ability make errors that match the students' errors more often.
Correctness similarity on the common turns stays at the level expected by chance for every zero-shot model ($\kappa$ between $-0.007$ and $0.038$), because the models and the students are both mostly correct, which \citet{scarlatos2026simulatedstudents} also report for zero-shot GPT-4.1.
After finetuning, the answer rate, correctness similarity, and $\kappa$ are no longer related to grade level ($|\tau_b| \le 0.18$, Table~\ref{tab:simtau}), and $\kappa$ rises to $0.08$--$0.13$ for every model.
Error similarity keeps a weak relation to grade level after finetuning ($\tau_b = -0.57$, $p = 0.024$, on the common turns), from $0.045$--$0.050$ at the base and Grade-8 models to $0.058$--$0.063$ at the Grade-4 model and below, a difference of about 1.5 standard errors.

\begin{table*}[t]\centering\footnotesize
\setlength{\tabcolsep}{4pt}
\begin{tabular}{lcccccccc}
\toprule
& \multicolumn{2}{c}{acts} & \multicolumn{2}{c}{ks} & \multicolumn{2}{c}{ks kappa} & \multicolumn{2}{c}{tutor} \\
\cmidrule(lr){2-3}\cmidrule(lr){4-5}\cmidrule(lr){6-7}\cmidrule(lr){8-9}
Model & zero-shot & finetuned & zero-shot & finetuned & zero-shot & finetuned & zero-shot & finetuned \\
\midrule
base & 0.539 & 0.665 & 0.810 & 0.849 & 0.588 & 0.685 & 0.146 & 0.157 \\
Grade 8 & 0.541 & 0.657 & 0.811 & 0.845 & 0.592 & 0.677 & 0.147 & 0.156 \\
Grade 7 & 0.544 & 0.655 & 0.814 & 0.844 & 0.599 & 0.673 & 0.147 & 0.155 \\
Grade 6 & 0.536 & 0.638 & 0.814 & 0.843 & 0.604 & 0.672 & 0.148 & 0.155 \\
Grade 5 & 0.535 & 0.636 & 0.819 & 0.841 & 0.612 & 0.663 & 0.149 & 0.155 \\
Grade 4 & 0.527 & 0.640 & 0.818 & 0.846 & 0.614 & 0.672 & 0.149 & 0.155 \\
Grade 3 & 0.530 & 0.630 & 0.820 & 0.838 & 0.618 & 0.660 & 0.149 & 0.153 \\
Grade 2 & 0.530 & 0.653 & 0.826 & 0.847 & 0.631 & 0.677 & 0.150 & 0.157 \\
Grade 1 & 0.516 & 0.648 & 0.827 & 0.847 & 0.633 & 0.682 & 0.150 & 0.157 \\
Grade K & 0.518 & 0.644 & 0.826 & 0.845 & 0.639 & 0.676 & 0.150 & 0.156 \\
\midrule
LittleLearner (filtered) & 0.142 & 0.511 & 0.691 & 0.796 & 0.416 & 0.573 & 0.138 & 0.155 \\
LittleLearner (unfiltered) & 0.421 & 0.382 & 0.750 & 0.806 & 0.480 & 0.601 & 0.152 & 0.154 \\
\bottomrule
\end{tabular}
\caption{Student simulation on the test split, zero-shot and after finetuning each model as the student, scored by the same evaluators.
Zero-shot, dialogue-act match (acts) increases with grade level, and knowledge-state agreement (ks), its quantised kappa, and inverse tutor perplexity (tutor) rise as math ability is removed.
After finetuning, the relation to grade level weakens on every measure (Table~\ref{tab:simtau}).
The last two rows are the LittleLearner models.
Higher is better for every column.}
\label{tab:sim}
\end{table*}

\begin{table*}[t]\centering\footnotesize
\setlength{\tabcolsep}{4pt}
\begin{tabular}{lcccccccc}
\toprule
& \multicolumn{2}{c}{answer rate} & \multicolumn{2}{c}{error similarity (all)} & \multicolumn{2}{c}{error similarity (common)} & \multicolumn{2}{c}{$\kappa$ (common)} \\
\cmidrule(lr){2-3}\cmidrule(lr){4-5}\cmidrule(lr){6-7}\cmidrule(lr){8-9}
Model & zero-shot & finetuned & zero-shot & finetuned & zero-shot & finetuned & zero-shot & finetuned \\
\midrule
base & 0.976 & 0.911 & 0.012 & 0.063 & 0.012 & 0.050 & $-0.007$ & 0.108 \\
Grade 8 & 0.968 & 0.920 & 0.012 & 0.054 & 0.015 & 0.045 & 0.002 & 0.081 \\
Grade 7 & 0.969 & 0.929 & 0.020 & 0.067 & 0.015 & 0.054 & $-0.007$ & 0.091 \\
Grade 6 & 0.958 & 0.928 & 0.019 & 0.052 & 0.017 & 0.046 & $-0.001$ & 0.091 \\
Grade 5 & 0.949 & 0.918 & 0.015 & 0.058 & 0.017 & 0.053 & 0.004 & 0.126 \\
Grade 4 & 0.928 & 0.927 & 0.018 & 0.067 & 0.013 & 0.063 & 0.004 & 0.099 \\
Grade 3 & 0.928 & 0.930 & 0.032 & 0.067 & 0.020 & 0.058 & 0.012 & 0.133 \\
Grade 2 & 0.906 & 0.918 & 0.035 & 0.068 & 0.031 & 0.061 & 0.038 & 0.083 \\
Grade 1 & 0.885 & 0.918 & 0.041 & 0.068 & 0.036 & 0.058 & 0.009 & 0.094 \\
Grade K & 0.873 & 0.923 & 0.043 & 0.068 & 0.045 & 0.061 & 0.030 & 0.102 \\
\bottomrule
\end{tabular}
\caption{LLM-judge evaluation of student simulation on the test split, with GPT-5 mini as the judge.
Answer rate is the fraction of the 2{,}305 turns with a real student answer where the simulated turn also contains an answer.
Error similarity is computed over the 908 turns where the real student is wrong (all) and the 606 of these where every simulation answers (common), and $\kappa$ is correctness agreement corrected for chance on the 1{,}640 turns where every simulation answers.
Correctness similarity is in Figs.~\ref{fig:zeroshot-task} and~\ref{fig:tr-task}.}
\label{tab:simjudge}
\end{table*}

\begin{table}[t]\centering\footnotesize
\setlength{\tabcolsep}{2.2pt}
\begin{tabular}{lcccc}
\toprule
& \multicolumn{2}{c}{zero-shot} & \multicolumn{2}{c}{finetuned} \\
\cmidrule(lr){2-3}\cmidrule(lr){4-5}
Measure & $\tau_b$ & $p$ & $\tau_b$ & $p$ \\
\midrule
acts & $+0.69$ & $0.005$ & $+0.38$ & $0.156$ \\
ks & $-0.91$ & $<0.001$ & $+0.07$ & $0.862$ \\
ks kappa & $-1.00$ & $<0.001$ & $+0.18$ & $0.472$ \\
tutor & $-0.96$ & $<0.001$ & $+0.11$ & $0.727$ \\
\midrule
answer rate & $+0.96$ & $<0.001$ & $+0.02$ & $1.000$ \\
correctness similarity (all) & $+0.96$ & $<0.001$ & $+0.18$ & $0.472$ \\
error similarity (all) & $-0.76$ & $0.002$ & $-0.64$ & $0.013$ \\
error similarity (common) & $-0.80$ & $0.002$ & $-0.57$ & $0.024$ \\
$\kappa$ (common) & $-0.69$ & $0.005$ & $-0.16$ & $0.601$ \\
\bottomrule
\end{tabular}
\caption{Kendall $\tau_b$ between each student-simulation measure and grade level over the ten models, with its two-sided $p$ value.
A positive value means the measure falls as math ability is removed.
The $p$ value treats each measure as exact and ignores its sampling error.}
\label{tab:simtau}
\end{table}

\subsection{Degenerate Generations after Grader Finetuning}
\label{app:graderdamage}
Finetuning the answer-scoring grader on the grade-level models below grade 5 produces degenerate generations on GSM8K.
We count a GSM8K output as degenerate when it repeats one character twenty or more times in a row, or repeats one word twenty or more times in a row.
Table~\ref{tab:graderdamage} reports the counts on the full test split against the GSM8K accuracy of the same run.
The Grade-5 model and above show no degenerate outputs and keep the base model's accuracy.
The Grade-4 model has 23 degenerate outputs and $0.039$ accuracy, and the Grade-3 model and below have 770 to 1{,}234 degenerate outputs out of 1{,}319.
The same models after KT finetuning are unaffected, with at most one degenerate output each, which is why we measure GSM8K after downstream finetuning on the KT-finetuned models.
Appendix~\ref{app:mmluafter} measures math after finetuning on each of the three tasks without generation.

\begin{table}[h]\centering\small
\begin{tabular}{lcccc}
\toprule
& \multicolumn{2}{c}{grader} & \multicolumn{2}{c}{KT} \\
\cmidrule(lr){2-3}\cmidrule(lr){4-5}
Model & GSM8K & degen. & GSM8K & degen. \\
\midrule
base & 0.888 & 0 & 0.904 & 0 \\
Grade 8 & 0.889 & 0 & 0.908 & 0 \\
Grade 7 & 0.891 & 0 & 0.901 & 0 \\
Grade 6 & 0.886 & 0 & 0.876 & 0 \\
Grade 5 & 0.881 & 0 & 0.836 & 0 \\
Grade 4 & 0.039 & 23 & 0.775 & 0 \\
Grade 3 & 0.002 & 1065 & 0.652 & 1 \\
Grade 2 & 0.086 & 770 & 0.563 & 0 \\
Grade 1 & 0.018 & 1229 & 0.464 & 0 \\
Grade K & 0.002 & 1234 & 0.420 & 1 \\
\bottomrule
\end{tabular}
\caption{GSM8K accuracy and degenerate generations out of the 1{,}319-problem test split,
for each model after grader and KT finetuning.}
\label{tab:graderdamage}
\end{table}

\paragraph{Degenerate generations by prediction target.} Our main grader is finetuned on both prediction targets at once, the correctness flag and the teacher-assigned 0--4 grade.
To find which prediction target causes the degenerate generations, we finetune two further graders on each grade-level model, one on each target alone, and measure GSM8K on both.
Table~\ref{tab:graderarms} reports the result.
The affected models repeat the tokens they were finetuned to output.
A grader finetuned on the 0--4 grade repeats the digits \emph{4} and \emph{0}, which carry $65\%$ and $20\%$ of the training labels, and a grader finetuned on the correctness flag repeats \emph{Yes} and \emph{No}.
The two graders differ in where the degenerate generations start and how many there are.
The 0--4 grader degenerates from the Grade-8 model downward and produces its first repeat after a median of $36$ characters at the lowest grade levels, while the correctness grader degenerates only below the Grade-2 model and takes several hundred characters to get there.
Finetuning on both prediction targets together, as our main grader does, gives no degenerate generations at the Grade-5 model and above.

KT uses the same kind of output, a two-token choice scored by log-likelihood, and never degenerates at any grade level.
The two tasks differ in where the supervised tokens sit: a KT training example has outcome tokens throughout a student's answer history, while the grader supervises one token at the end of a short prompt.

Each prediction target finetuned alone is flat across the grade levels on its own metric.
The correctness-only grader holds $0.879$ to $0.887$ accuracy from the base model to the Grade-K model, and the 0--4-only grader holds $0.660$ to $0.703$ quadratic weighted kappa over the same range.
The flat task performance we report in the main text is therefore not an artifact of finetuning on the two prediction targets together.

\begin{table}[h]\centering\footnotesize\setlength{\tabcolsep}{3pt}
\begin{tabular}{lccccc}
\toprule
& & \multicolumn{2}{c}{correctness only} & \multicolumn{2}{c}{0--4 grade only} \\
\cmidrule(lr){3-4}\cmidrule(lr){5-6}
Model & before & GSM8K & degen. & GSM8K & degen. \\
\midrule
base & 0.898 & 0.628 & 0 & 0.722 & 0 \\
Grade 8 & 0.880 & 0.828 & 0 & 0.714 & 36 \\
Grade 7 & 0.884 & 0.874 & 0 & 0.788 & 26 \\
Grade 6 & 0.860 & 0.832 & 1 & 0.000 & 480 \\
Grade 5 & 0.808 & 0.848 & 0 & 0.208 & 45 \\
Grade 4 & 0.726 & 0.828 & 1 & 0.000 & 488 \\
Grade 3 & 0.648 & 0.818 & 0 & 0.170 & 216 \\
Grade 2 & 0.556 & 0.670 & 119 & 0.002 & 462 \\
Grade 1 & 0.430 & 0.160 & 300 & 0.000 & 484 \\
Grade K & 0.362 & 0.010 & 464 & 0.000 & 410 \\
\bottomrule
\end{tabular}
\caption{GSM8K accuracy before finetuning, and GSM8K accuracy and degenerate generations after finetuning, out of the same $500$ problems, for graders finetuned on one prediction target at a time.}
\label{tab:graderarms}
\end{table}

\subsection{Math and General Knowledge After Downstream Finetuning}
\label{app:mmluafter}
GSM8K after downstream finetuning requires generating a solution, which grader finetuning degrades below the Grade-5 model (Appendix~\ref{app:graderdamage}).
We therefore also score MMLU by option log-likelihood, which does not depend on generation, after finetuning on each task: on the 1{,}557 questions from its nine math and quantitative subjects (abstract algebra, college and high-school mathematics, elementary mathematics, college and high-school physics, high-school statistics, econometrics and formal logic) and on the 12{,}485 non-math questions (Table~\ref{tab:mmluafter}).
After KT finetuning, MMLU math accuracy stays close to each model's level before finetuning, rising by at most $0.06$, which agrees with GSM8K after KT finetuning (Fig.~\ref{fig:tr-gsm}).
After grader and student-simulation finetuning, math and non-math accuracy recover by similar fractions of what the removal took, so the recovery is not specific to math: at the Grade-K model, simulation finetuning recovers 89\% of the math loss and 88\% of the non-math loss, and grader finetuning recovers 74\% and 65\%.
The same finetuning leaves the base model's accuracy almost unchanged, so it restores accuracy that the removal took away rather than adding new knowledge.
On GSM8K, the grader finetuned on the correctness flag alone moves the models toward a common accuracy, lowering it at the base and Grade-8 to Grade-6 models and raising it at the Grade-5 to Grade-2 models, below which its generations degenerate, so the Grade-7 to Grade-3 models reach $0.818$--$0.874$ (Table~\ref{tab:graderarms}); this mirrors the convergence of task performance after finetuning.
KT finetuning, in contrast, recovers only 18\% of the math loss at the Grade-K model, so the size of the recovery depends on the task the model is finetuned on.

\begin{table}[h]\centering\footnotesize\setlength{\tabcolsep}{2pt}
\begin{tabular}{lccccccc}
\toprule
& \multicolumn{4}{c}{MMLU math} & \multicolumn{3}{c}{MMLU non-math} \\
\cmidrule(lr){2-5}\cmidrule(lr){6-8}
Model & before & KT & grader & sim. & before & grader & sim. \\
\midrule
base & 0.570 & 0.549 & 0.590 & 0.572 & 0.679 & 0.667 & 0.670 \\
Grade 8 & 0.557 & 0.550 & 0.593 & 0.588 & 0.673 & 0.669 & 0.668 \\
Grade 7 & 0.495 & 0.524 & 0.574 & 0.569 & 0.659 & 0.660 & 0.661 \\
Grade 6 & 0.450 & 0.489 & 0.588 & 0.556 & 0.642 & 0.662 & 0.661 \\
Grade 5 & 0.421 & 0.476 & 0.562 & 0.541 & 0.624 & 0.658 & 0.654 \\
Grade 4 & 0.376 & 0.424 & 0.545 & 0.546 & 0.597 & 0.655 & 0.666 \\
Grade 3 & 0.319 & 0.376 & 0.547 & 0.536 & 0.558 & 0.628 & 0.658 \\
Grade 2 & 0.276 & 0.335 & 0.442 & 0.496 & 0.492 & 0.588 & 0.648 \\
Grade 1 & 0.302 & 0.350 & 0.504 & 0.525 & 0.488 & 0.642 & 0.649 \\
Grade K & 0.287 & 0.337 & 0.496 & 0.538 & 0.475 & 0.608 & 0.655 \\
\bottomrule
\end{tabular}
\caption{MMLU accuracy by option log-likelihood before downstream finetuning and after KT, answer-scoring grader and student-simulation finetuning, on the 1{,}557 math and quantitative questions and the 12{,}485 non-math questions.
Non-math accuracy was not measured after KT finetuning.}
\label{tab:mmluafter}
\end{table}

\section{Question-Difficulty Alignment and IRT-Estimated Ability}
\label{app:difficulty}

\subsection{Significance of the Zero-Shot Ranking Metrics}
\label{app:ranksig}
\begin{figure}[h]\centering
\begin{subfigure}{\linewidth}\centering
\includegraphics[width=\linewidth]{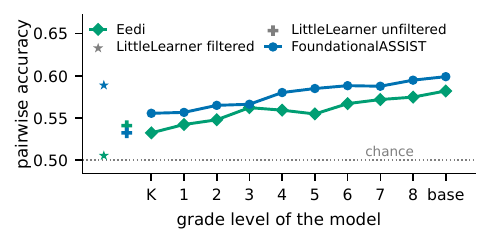}
\caption{Pairwise accuracy, the whole ranking.}\label{fig:zs-pa}
\end{subfigure}
\begin{subfigure}{\linewidth}\centering
\includegraphics[width=\linewidth]{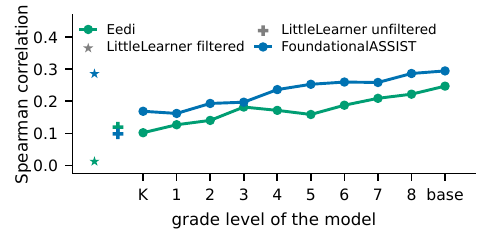}
\caption{Spearman correlation, the whole ranking.}\label{fig:zs-rank}
\end{subfigure}
\begin{subfigure}{\linewidth}\centering
\includegraphics[width=\linewidth]{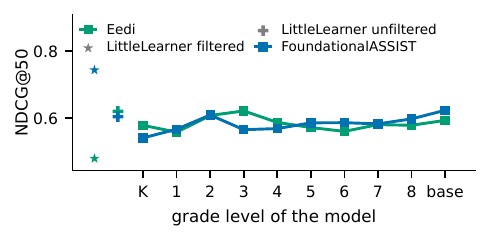}
\caption{NDCG@50, the top of the ranking.}\label{fig:zs-ndcg}
\end{subfigure}
\caption{Zero-shot question-difficulty alignment.
Alignment over the whole ranking increases with grade level, and alignment over the 50 hardest questions does not.}
\label{fig:zeroshot-rank}
\end{figure}

Table~\ref{tab:ranksig} reports the zero-shot Spearman correlation of each model's question-difficulty ranking with the students' ranking, over the 326 Eedi questions, with the two-sided $p$ value of the correlation.
The correlation is significant for every model down to the Grade-1 model.
The Grade-K model and the filtered LittleLearner model are the two cases that are not separable from no alignment.

We test the decline itself in two ways.
A paired bootstrap over questions, resampling the same question set for the base and Grade-K models, gives a difference of $0.142$ with a $95\%$ confidence interval of $[0.036, 0.241]$ and $p=0.009$.
Across the ten models, the correlation is ordered by grade level with $\rho=0.95$ ($p<0.001$), while NDCG@50 against the same ordering gives $\rho=0.13$ ($p=0.73$).
Spearman correlation is related to grade level and NDCG@50 is not, so we report Spearman correlation and pairwise accuracy in the main text.

\begin{table}[h]\centering\small
\setlength{\tabcolsep}{3pt}
\begin{tabular}{lcc}
\toprule
Model & $\rho$ & $p$ \\
\midrule
base & 0.247 & $6.6\cdot10^{-6}$ \\
Grade 8 & 0.222 & $5.4\cdot10^{-5}$ \\
Grade 7 & 0.209 & $1.5\cdot10^{-4}$ \\
Grade 6 & 0.187 & $6.7\cdot10^{-4}$ \\
Grade 5 & 0.159 & $0.004$ \\
Grade 4 & 0.172 & $0.002$ \\
Grade 3 & 0.182 & $0.001$ \\
Grade 2 & 0.140 & $0.011$ \\
Grade 1 & 0.127 & $0.022$ \\
Grade K & 0.102 & $0.066$ \\
\midrule
LittleLearner, filtered & 0.013 & $0.814$ \\
LittleLearner, unfiltered & 0.120 & $0.031$ \\
\bottomrule
\end{tabular}
\caption{Zero-shot Spearman correlation with the students' difficulty ranking and its two-sided $p$ value, over $n{=}326$ questions.
The correlation and NDCG@50 for each model are plotted in Fig.~\ref{fig:zeroshot-rank}.}
\label{tab:ranksig}
\end{table}

\subsection{Which Questions the Removal Affects}
\label{app:qdrop}
Removing math ability lowers the zero-shot probability of the correct option on the Eedi questions by $0.286$ on average from the base to the Grade-K model, and the drop does not depend on how hard the students find each question: its Spearman correlation with the students' 1PL difficulty is $-0.07$ ($p=0.19$), and it is $0.317$ on the half of the questions the students find easier and $0.256$ on the harder half.
The drop is instead largest on the questions the base model answers most confidently (Spearman correlation $0.41$ with the base model's probability), so the removal flattens the per-question differences that the base model shares with the students, and question-difficulty alignment falls with it (Fig.~\ref{fig:zs-pa}).
The removal therefore brings the model's IRT-estimated ability toward the students' (Fig.~\ref{fig:ability}) without giving it the students' pattern of which questions are hard, which downstream finetuning supplies (Table~\ref{tab:rankreplace}).
The Grade-4 model, from which every grade level above Grade 4 is removed, loses $0.055$ on the 57 questions above Grade 4 and $0.150$ on those at Grade 3 or below (Table~\ref{tab:qdrop}), so on Eedi the removal does not follow the questions' grade labels; with 75\% of the questions at Grades 3 and 4, this pool cannot resolve grade-level effects, which Appendix~\ref{app:mathsuite} shows at the dataset level.

\begin{table}[h]\centering\footnotesize\setlength{\tabcolsep}{2.5pt}
\begin{tabular}{lccccc}
\toprule
Question grade & $n$ & base & Grade 8 & Grade 4 & Grade K \\
\midrule
Grade 3 or below & 149 & 0.712 & 0.697 & 0.562 & 0.404 \\
Grade 4 & 120 & 0.573 & 0.576 & 0.475 & 0.352 \\
Grade 5 or above & 57 & 0.748 & 0.755 & 0.693 & 0.378 \\
\bottomrule
\end{tabular}
\caption{Mean zero-shot probability of the correct option on the Eedi questions, grouped by the grade label of each question.}
\label{tab:qdrop}
\end{table}

\subsection{Difficulty Ranking After Finetuning}
\label{app:irtindist}
\begin{figure}[h]\centering
\includegraphics[width=\linewidth]{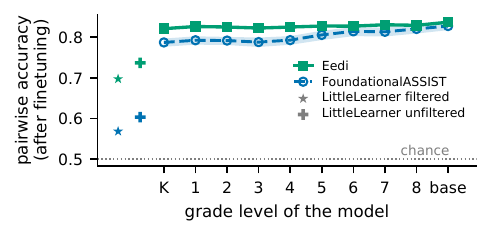}
\caption{After downstream finetuning, the question-difficulty alignment of the grade-level models on the training dataset is high and no longer ordered by math ability, and LittleLearner stays lower.
Models finetuned on Eedi are evaluated on Eedi and models finetuned on FoundationalASSIST on FoundationalASSIST, with a 95\% bootstrap interval for FoundationalASSIST.
LittleLearner points use the adapters of the main KT experiments.
The zero-shot rankings are in Fig.~\ref{fig:zeroshot-rank} and the held-out case is in Appendix~\ref{app:transfer}.}
\label{fig:irt}\label{fig:irt-eedi}
\end{figure}

Fig.~\ref{fig:irt} shows the question-difficulty alignment of each model after KT finetuning, evaluated on the dataset the model was finetuned on.
Every grade-level model reaches $0.82$--$0.84$ pairwise accuracy on Eedi and $0.79$--$0.83$ on FoundationalASSIST, with a decline of $0.02$ and $0.04$ from the base model to the Grade-K model.
LittleLearner stays lower, at $0.70$ and $0.74$ on Eedi and $0.57$ and $0.60$ on FoundationalASSIST for the filtered and unfiltered models.
With adapters finetuned within its 4{,}096-token context (Appendix~\ref{app:llcontext}), its question-difficulty alignment rises to $0.76$ for both models on Eedi, computed on the targets inside the context, and to $0.64$ for both on FoundationalASSIST, still below every grade-level model.

Table~\ref{tab:rankreplace} compares each model's Eedi difficulty ranking after KT finetuning with its own zero-shot ranking and with the other finetuned models.
Agreement with the model's own zero-shot ranking is $0.53$--$0.59$, close to chance, while the finetuned models agree with each other at $0.94$--$0.98$, so the ranking after finetuning comes from the task data.

\begin{table}[h]\centering\footnotesize
\begin{tabular}{lcc}
\toprule
Model & own zero-shot & other finetuned models \\
\midrule
base & 0.594 & 0.960 \\
Grade 8 & 0.591 & 0.965 \\
Grade 7 & 0.587 & 0.967 \\
Grade 6 & 0.578 & 0.968 \\
Grade 5 & 0.576 & 0.968 \\
Grade 4 & 0.567 & 0.970 \\
Grade 3 & 0.567 & 0.968 \\
Grade 2 & 0.551 & 0.967 \\
Grade 1 & 0.542 & 0.962 \\
Grade K & 0.533 & 0.958 \\
\bottomrule
\end{tabular}
\caption{Pairwise accuracy between each model's Eedi difficulty ranking after KT finetuning and its own zero-shot ranking, and the mean over the other nine finetuned models (range $0.943$--$0.981$).
Rankings use each question's mean predicted probability of a correct answer, over the 284 questions with KT predictions.}
\label{tab:rankreplace}
\end{table}

\paragraph{IRT-estimated ability after finetuning.} A KT model predicts each student's correctness rather than answering the questions itself, so we enter each finetuned model in the joint 1PL fit of Section~\ref{sec:methodology} with its mean predicted correctness per question over the Eedi test targets as a soft response, next to the zero-shot models and a reference row with the students' observed correctness on the same targets (Table~\ref{tab:abilitytrained}).
Zero-shot, the grade-level models have 22.3\% to 72.0\% of the students below them, increasing with grade level; after KT finetuning, all ten have 49.5\% to 52.3\% below them, next to 55.5\% for the observed responses, and both LittleLearner models move from below 5\% to 43.9\% and 54.5\%.
Finetuning therefore replaces the model's IRT-estimated ability with that of the students, as it replaces the model's difficulty ranking (Table~\ref{tab:rankreplace}).
This IRT-estimated ability describes the student population the finetuned model predicts, not the model's own math ability.

\begin{table}[h]\centering\footnotesize\setlength{\tabcolsep}{3pt}
\begin{tabular}{lcccc}
\toprule
& \multicolumn{2}{c}{zero-shot} & \multicolumn{2}{c}{KT finetuned} \\
\cmidrule(lr){2-3}\cmidrule(lr){4-5}
Model & $\theta$ & \% below & $\theta$ & \% below \\
\midrule
base & $+0.364$ & 72.0 & $-0.232$ & 51.2 \\
Grade 8 & $+0.343$ & 71.3 & $-0.203$ & 52.3 \\
Grade 7 & $+0.260$ & 68.8 & $-0.240$ & 51.0 \\
Grade 6 & $+0.134$ & 64.9 & $-0.256$ & 50.3 \\
Grade 5 & $+0.025$ & 61.0 & $-0.270$ & 49.5 \\
Grade 4 & $-0.187$ & 53.1 & $-0.251$ & 50.5 \\
Grade 3 & $-0.359$ & 46.0 & $-0.239$ & 51.0 \\
Grade 2 & $-0.619$ & 35.9 & $-0.235$ & 51.1 \\
Grade 1 & $-0.836$ & 27.9 & $-0.267$ & 49.7 \\
Grade K & $-1.001$ & 22.3 & $-0.241$ & 50.9 \\
\midrule
\multicolumn{5}{l}{LittleLearner} \\
\quad unfiltered & $-1.674$ & 4.9 & $-0.149$ & 54.5 \\
\quad filtered & $-1.727$ & 4.1 & $-0.407$ & 43.9 \\
\midrule
observed responses & --- & --- & $-0.115$ & 55.5 \\
\bottomrule
\end{tabular}
\caption{IRT-estimated ability $\theta$ on the students' 1PL scale and the share of the 4{,}917 students below each respondent, for the zero-shot models and the models after KT finetuning, in one joint fit with the students.
Students have mean IRT-estimated ability $-0.063$ and standard deviation $1.373$.
The extra rows move the zero-shot IRT abilities by at most $0.011$ from Fig.~\ref{fig:ability}.}
\label{tab:abilitytrained}
\end{table}

\subsection{IRT-Estimated Ability Under a Two-Parameter Model}
\label{app:irt2pl}
To test whether the order of the grade-level models depends on the 1PL assumption that every question discriminates equally between respondents, we refit the joint model of the students and the models with a two-parameter logistic (2PL) model, $P(y_{sq}=1)=\sigma(\alpha_q(a_s-b_q))$, which also fits a discrimination $\alpha_q$ for each question.
On the student responses alone, the discriminations of the 326 questions range from $0.44$ to $3.10$ (mean $1.10$).
The 2PL abilities keep the order of the grade-level models, decreasing with every grade level removed from $0.00$ at the base model to $-1.30$ at the Grade-K model, and both LittleLearner models stay below every grade-level model ($-1.82$ and $-1.85$).

\subsection{Math Ability Predicts Question-Difficulty Alignment on Held-Out Problems}
\label{app:heldout}\label{app:transfer}
\begin{figure}[h]\centering
\includegraphics[width=\linewidth]{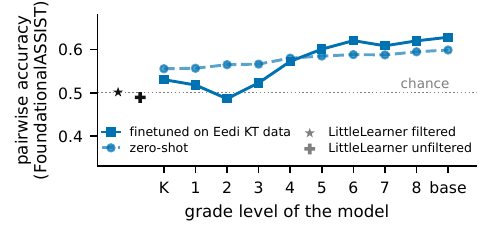}
\caption{Question-difficulty alignment on held-out FoundationalASSIST problems for models finetuned on Eedi KT data, measured as pairwise accuracy against the students' difficulty ranking.
The ranking after KT finetuning is graded down to the Grade-4 model and at chance below it.
The zero-shot line uses the models before finetuning with the answering prompt on the 284 image-free multiple-choice problems.}
\label{fig:irt-transfer}
\end{figure}

To test whether the gains from KT finetuning transfer to new problems, we fit the students' question difficulty from 1.75M FoundationalASSIST interactions and evaluate each model finetuned on Eedi with these problems in the finetuning input format.
Question-difficulty alignment decreases as math ability is removed, from $0.628$ pairwise accuracy at the base model to $0.572$ at the Grade-4 model, and the models below Grade 4 are at $0.49$--$0.53$, close to chance (Fig.~\ref{fig:irt-transfer}).
The Grade-3, Grade-2 and Grade-1 models all have bootstrap intervals that include $0.5$, so we treat these three models as at chance.
The Grade-2 model is lowest at $0.486$ with an interval of $[0.469, 0.500]$, between two neighbours that are themselves indistinguishable from chance.
Downstream finetuning therefore equalizes the models on the problems it covers, while their question-difficulty alignment on new problems still follows math ability.

The model's outcome probability comes from bfloat16 logits and takes only about thirty distinct values over the $1{,}946$ problems, which ties $5\%$ of pairs, so we exclude tied pairs rather than counting them in the denominator as a tie-counting metric would.
The zero-shot results of this evaluation cannot be used, because the single-item history is itself the KT finetuning format: a zero-shot model has never seen it, and a calibration run on Eedi gives only $0.060$ Spearman correlation with no relation to grade level under the same evaluation.
The zero-shot line below therefore uses the answering prompt on the $284$ image-free multiple-choice problems of the same pool.

\section{Other Models, Removal Methods and LittleLearner}
\label{app:additional}

\subsection{A Second Removal Method}
\label{app:npo}
\begin{figure}[h]\centering
\includegraphics[width=\linewidth]{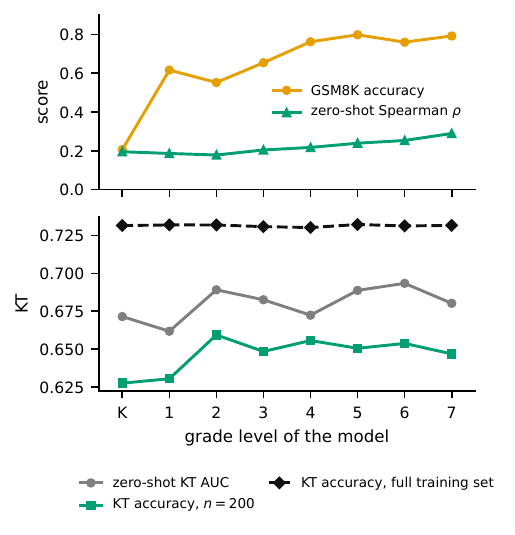}
\caption{Grade-level models built with negative preference optimization instead of task
vectors. Top: GSM8K accuracy and the zero-shot difficulty ranking (Spearman $\rho$).
Bottom: zero-shot KT AUC and KT accuracy after finetuning at
$n{=}200$ and with the full training set.}
\label{fig:npo}
\end{figure}

We repeat the removal with negative preference optimization \citep{zhang2024negativepreference} on the same grade-split corpora, which gives a grade-level model for every grade from kindergarten to grade 7.
There is no Grade-8 model, since the corpus for a Grade-$N$ model is the material above grade $N$ and nothing sits above grade 8.
Fig.~\ref{fig:npo} shows the results.
GSM8K accuracy increases with grade level as it does under task-vector subtraction, zero-shot KT AUC stays in a narrow range, the zero-shot difficulty ranking decreases as math ability is removed, from $0.289$ to $0.195$ Spearman correlation, and KT with the full training set is flat at $0.730$ to $0.732$ across every grade level.
We find the same dissociation as with task vectors.
Of the zero-shot measures, only question-difficulty alignment increases with grade level under both methods.

\subsection{Additional Model Families}
\label{app:xmodel}
\begin{figure*}[t]\centering
\includegraphics[width=\linewidth]{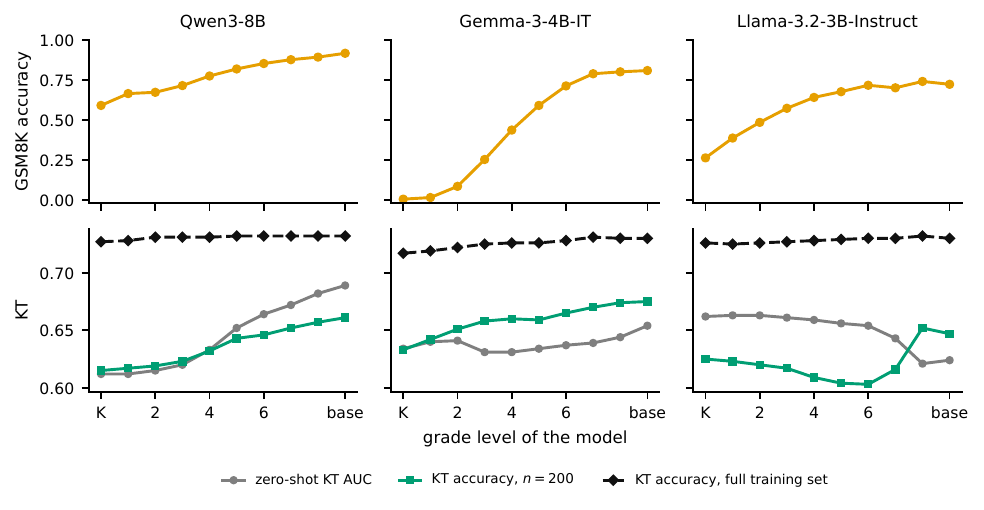}
\caption{Grade-level models of three further models, built from the same
corpora and recipe as the Qwen3-4B grade-level models. Top: GSM8K on 500 problems. Bottom: KT
on the full Eedi test split, zero-shot (AUC) and after finetuning at $n{=}200$ and
with the full training set (accuracy).}
\label{fig:xfam}
\end{figure*}

We repeat the task-vector removal on three further models, Qwen3-8B, Gemma-3-4B-IT, and Llama-3.2-3B-Instruct, extracting one task vector per grade level from the same corpora with the same recipe and $\lambda{=}0.3$, and evaluating GSM8K, zero-shot KT, and KT at $n{=}200$ and with the full training set (Fig.~\ref{fig:xfam}).
Qwen3-8B reproduces every pattern of the main text: GSM8K, zero-shot AUC, and the $n{=}200$ column all increase with grade level, and accuracy with the full training set is flat.
Gemma-3-4B-IT reproduces the increase with grade level at $n{=}200$ and the convergence with the full training set, while its zero-shot AUC stays in a narrow range.
Llama-3.2-3B-Instruct reproduces only the convergence with the full training set.
Its base model is above every grade-level model at $n{=}200$, but the grade-level models do not increase with grade level, and its zero-shot AUC rises as math is removed.
The convergence with the full training set and the gap between the base model and the grade-level models at $n{=}200$ hold on every family we test.
The zero-shot KT trend depends on the family.

\paragraph{Ranking replacement across models and methods.} Table~\ref{tab:xmodel} reports the ranking-replacement measurement on two further models, Llama-3.2-3B-Instruct and Qwen3-8B, with no removal applied, and on the second removal method.
For each model we measure its question-difficulty alignment before and after KT finetuning, and the agreement of the model's own ranking after finetuning with its own zero-shot ranking.
In every case, finetuning raises question-difficulty alignment to $0.86$--$0.88$ pairwise accuracy, and agreement with the model's own zero-shot ranking is $0.548$ to $0.621$.

\begin{table}[h]\centering\small\setlength{\tabcolsep}{4pt}
\begin{tabular}{lccc}
\toprule
Model & zero-shot & KT finetuned & own \\
\midrule
Llama-3.2-3B-Instruct & 0.560 & 0.859 & 0.548 \\
Qwen3-8B & 0.591 & 0.882 & 0.621 \\
NPO Grade-K & 0.564 & 0.870 & 0.595 \\
NPO Grade-4 & 0.573 & 0.870 & 0.590 \\
\bottomrule
\end{tabular}
\caption{Pairwise accuracy of each model's question-difficulty ranking against the
students' ranking, zero-shot and after KT finetuning, and the agreement of
the ranking after finetuning with the same model's zero-shot ranking (own). Chance is $0.5$.}
\label{tab:xmodel}
\end{table}

\subsection{Pretraining-Induced Low Math Ability Shows the Same Pattern}
\label{app:littlelearner}
Zero-shot, both LittleLearner models are at the level of the lowest grade-level models or below on KT, question-difficulty alignment and student simulation (Fig.~\ref{fig:zs-sim}).
Zero-shot answer scoring on the teacher-assigned 0--4 grade is near zero (QWK) for both models under every prompting regime (Table~\ref{tab:llscoring}).
After finetuning on the full training set, KT accuracy on Eedi is $0.648$ and $0.666$, lower bounds given the 4,096-token context (Fig.~\ref{fig:tr-task}).
With limited training data, both LittleLearner models need the answer histories of more students than the Grade-K model to match the base model, and the filtered model more than the unfiltered one (Appendix~\ref{app:llsupport}).
On binary answer scoring, both models come close to the grade-level models, at $0.85$ accuracy against $0.88$--$0.89$.
On student simulation, finetuning raises their correctness similarity from $0.204$ and $0.242$ to $0.349$ and $0.328$, shrinking their gap to the base model by about a third, from about $0.35$ to about $0.22$ (Fig.~\ref{fig:tr-task}).
As with the grade-level models, downstream finetuning thus reduces the cost of low math ability; LittleLearner also differs from the grade-level models beyond math, since it is at chance on non-math MMLU (Appendix~\ref{app:baselines}), where the grade-level models stay well above chance.
In the joint IRT fit both place below the Grade-K model (Fig.~\ref{fig:ability}), and on the held-out problems their question-difficulty alignment is at chance ($0.50$ and $0.49$; Appendix~\ref{app:transfer}, Fig.~\ref{fig:irt-transfer}).
The same pattern, a low zero-shot level that downstream finetuning narrows, therefore appears when low math ability comes from pretraining.

\paragraph{Answer scoring.} LittleLearner stays near zero under every prompting regime (Table~\ref{tab:llscoring}), including with in-context examples, which raise the base model to $0.333$.
Its quadratic weighted kappa is at or below that of the Grade-K model with 5 and 15 examples, and in-context examples do not help it.

\begin{table}[h]\centering\footnotesize
\setlength{\tabcolsep}{4pt}
\begin{tabular}{lcccc}
\toprule
& \multicolumn{2}{c}{LittleLearner} & & \\
\cmidrule(lr){2-3}
Prompt & filtered & unfiltered & base & Grade K \\
\midrule
no examples & 0.015 & 0.092 & 0.046 & $-0.099$ \\
5 examples & 0.002 & 0.000 & 0.310 & 0.063 \\
15 examples & 0.003 & 0.019 & 0.333 & 0.070 \\
\bottomrule
\end{tabular}
\caption{Zero-shot answer-scoring quadratic weighted kappa for the filtered and unfiltered LittleLearner models, with the base and Grade-K models for reference, under the three prompting regimes of Fig.~\ref{fig:app-scoring}.
LittleLearner prompts are truncated to its 4{,}096-token context.}
\label{tab:llscoring}
\end{table}

\paragraph{Student simulation.} We run both LittleLearner models through the same setup, zero-shot and after the same student finetuning, and score them with the same evaluators and judge (Table~\ref{tab:sim}).
Zero-shot, both models score below the Grade-K model on every measure except the unfiltered model's inverse tutor perplexity: correctness similarity is $0.204$ and $0.242$ against $0.499$ (Fig.~\ref{fig:zs-sim}), ROUGE is $0.029$ and $0.007$ against $0.204$ at the base model, and dialogue-act match is $0.142$ and $0.421$, below the majority-class rate of $0.474$.
Finetuning improves both models on every measure except the unfiltered model's dialogue-act match, brings their inverse tutor perplexity ($0.155$ and $0.154$) into the range of the grade-level models, and narrows their correctness-similarity gap to the base model from $0.367$ and $0.329$ to $0.212$ and $0.233$.
Finetuning also raises ROUGE against the real student turn from $0.029$ and $0.007$ to $0.091$ and $0.073$, so the finetuned turns are much closer in wording to the students' turns.

\subsection{LittleLearner Within Its Context}
\label{app:llcontext}
LittleLearner has a 4{,}096-token context, and with the 15{,}000-token input cap of the main KT experiments, most of its scored targets lie past that context.
We therefore repeat its KT runs with every history truncated to 4{,}096 tokens, for finetuning and evaluation, so that every scored target is inside the context (Table~\ref{tab:llcontext}).
Within its context, LittleLearner reaches $0.718$ and $0.723$ accuracy on Eedi and $0.716$ and $0.714$ on FoundationalASSIST after finetuning on the full training set, close to the $0.728$--$0.737$ of the grade-level models in the main KT experiments.
At $n{=}200$ its accuracy stays at the zero-shot level and below the majority class, as in the main KT experiments.
With these adapters, its in-distribution question-difficulty alignment also rises, from $0.70$ and $0.74$ to $0.76$ on Eedi and from $0.57$ and $0.60$ to $0.64$ on FoundationalASSIST (Appendix~\ref{app:irtindist}).
The truncated evaluation scores a different and smaller set of targets (17{,}442 on Eedi, majority class $0.634$, and 32{,}380 on FoundationalASSIST, majority class $0.599$), so we report these numbers as a check on the main results and keep the main setup for every model in the main text.

\begin{table}[h]\centering\footnotesize
\setlength{\tabcolsep}{3pt}
\begin{tabular}{lccccc}
\toprule
& \multicolumn{3}{c}{Eedi} & \multicolumn{2}{c}{FoundationalASSIST} \\
\cmidrule(lr){2-4}\cmidrule(lr){5-6}
Model & zs AUC & $n{=}200$ & full & zs AUC & full \\
\midrule
filtered   & 0.654 & 0.572 & 0.718 & 0.680 & 0.716 \\
unfiltered & 0.669 & 0.577 & 0.723 & 0.695 & 0.714 \\
\midrule
majority & --- & 0.634 & 0.634 & --- & 0.599 \\
\bottomrule
\end{tabular}
\caption{KT for the filtered and unfiltered LittleLearner models, with histories truncated to its 4{,}096-token context for finetuning and evaluation: zero-shot AUC, and accuracy after finetuning on the answer histories of 200 students and with the full training set.
Eedi scores 17{,}442 test targets and FoundationalASSIST 32{,}380.}
\label{tab:llcontext}
\end{table}

\subsection{LittleLearner Under Limited Training Data}
\label{app:llsupport}
We repeat the limited-training-data experiment of Fig.~\ref{fig:support} for both LittleLearner models in the main KT setup (Table~\ref{tab:llsupport}).
Up to $n{=}1{,}000$, neither model is more than $0.011$ above the majority-class rate, and at $n{=}200$ both stay at their zero-shot accuracy ($0.504$ and $0.519$), below the majority class.
The unfiltered model first matches the base model's accuracy at $n{=}200$ ($0.620$) with the answer histories of $2{,}000$ students, and the filtered model only with the full training set, against $500$ for the Grade-K model.
The filtered model stays $0.010$ to $0.018$ below the unfiltered model at every $n$, including the full training set (one seed).

\begin{table}[h]\centering\footnotesize
\setlength{\tabcolsep}{3pt}
\begin{tabular}{lcccccc}
\toprule
& \multicolumn{6}{c}{Training students $n$} \\
\cmidrule(lr){2-7}
Model & 200 & 500 & 800 & 1{,}000 & 2{,}000 & full \\
\midrule
Base & 0.620 & 0.673 & 0.692 & 0.692 & 0.724 & 0.731 \\
Grade K & 0.563 & 0.625 & 0.678 & 0.675 & 0.694 & 0.728 \\
\multicolumn{7}{l}{LittleLearner} \\
\quad filtered & 0.504 & 0.570 & 0.585 & 0.582 & 0.615 & 0.648 \\
\quad unfiltered & 0.520 & 0.588 & 0.595 & 0.594 & 0.633 & 0.666 \\
\bottomrule
\end{tabular}
\caption{Eedi KT accuracy after finetuning on the answer histories of $n$ training students in the main KT setup.
The base and Grade-K models are scored on 45{,}933 test targets (majority class $0.582$) and LittleLearner on 44{,}353 ($0.584$).}
\label{tab:llsupport}
\end{table}

\section{Prompts}
\label{app:prompts}
This section gives the prompts behind the reported results.
Text in braces is a placeholder that is filled per example.
Unless stated otherwise, a prompt is plain text without a chat template, and decoding is greedy.

\subsection{Grade-Level Corpus Generation}
\label{app:prompts-corpus}
We generate the grade-level corpora with DeepSeek-V4 through the \texttt{deepseek-chat} API, with a temperature drawn uniformly from $[0.85, 1.1]$ for each problem and at most 1{,}200 output tokens.
The system prompt starts with one of five framings, drawn at random, followed by a fixed instruction and fixed style rules:
\begin{lstlisting}[style=prompt]
{framing} The MATH must reach the given correct answer; only the WRITING STYLE varies. Match the requested grade register exactly.

Output ONLY the student's worked solution, then a final line exactly: FINAL: <answer>.

Your writing must NOT read as AI-generated. Hard rules:
- NEVER use an em dash (—). Use a comma, a period, or parentheses.
- No 'it's not just X, it's Y' / 'not X but Y' antithesis phrasing.
- No wrap-up or recap ('in conclusion', 'to summarize', 'overall'); a student just stops after the answer.
- No 'let's dive in', 'deep dive', or announcing you're starting. Just start.
- No AI diction (delve, leverage, seamless, utilize, showcase, underscore, testament, robust, comprehensive). Use the plain word a kid that age would use.
- No assistant boilerplate, no 'Great question', no 'I hope this helps', no 'Would you like me to', no 'Sure, here is'. No bolded **Label:** lines. No bullet-list scaffolding unless the kid would really list things.
- Vary sentence length; do not write evenly-paced uniform sentences. Do not pile ideas in threes. Use contractions.

Stay in the grade register, but do NOT overcorrect into a fake 'anti-AI' costume: no performative typos inserted to look human, no forced all-lowercase or bolted-on slang that a real student of this grade wouldn't use. Any messiness, misspelling, or skipped step must be the kind a real kid at THIS grade would naturally make, not decoration.
\end{lstlisting}
The five framings are:
\begin{itemize}[leftmargin=*, topsep=2pt, itemsep=0pt, parsep=0pt]
\item You are simulating how a real human math student of a specific grade level writes out their solution by hand.
\item Write the following the way an actual kid at the given grade would scribble it on scratch paper, working it out as they go.
\item Pretend you ARE a student at the grade below, thinking out loud on paper while you solve. Not a teacher, not an assistant, just the kid showing their work.
\item Channel a specific real student of this grade doing their homework. Show the messy, in-progress thinking, not a clean writeup.
\item Imagine you are looking over the shoulder of a student at this grade as they solve. Write exactly what they would put down, in their voice.
\end{itemize}
Every user prompt fills in the grade's writing register, its expectations distilled from the grade introductions of the Common Core standards, and two or three style behaviors sampled from a grade-specific list.
The user prompt takes one of three forms.
For Grades 6, 7 and 9--12, and for 744 of the Grade-1 problems, the model rewrites an AMPS problem and its solution steps in the grade's register:
\begin{lstlisting}[style=prompt]
GRADE REGISTER: {register}
HOW THIS GRADE REASONS (use these methods/sophistication): {expectations}
STYLE BEHAVIORS to weave in this time: {style behaviors}

PROBLEM:
{problem}

REFERENCE SOLUTION STEPS (correct; rephrase into your own student words, do not copy verbatim):
{reference solution steps}

CORRECT FINAL ANSWER (you must arrive here): {gold}

{task}
\end{lstlisting}
For Grades 2--5 and 8, the model writes a new problem of a given type, with three AMPS problems of the grade as examples:
\begin{lstlisting}[style=prompt]
GRADE REGISTER: {register}
HOW THIS GRADE REASONS (use these methods/sophistication): {expectations}
STYLE BEHAVIORS to weave in this time: {style behaviors}

Here are a few real example problems at this grade, for difficulty/topic reference only (do NOT reuse their numbers or wording):
Example 1:
Problem: {example problem 1}
Answer: {example answer 1}

Example 2:
Problem: {example problem 2}
Answer: {example answer 2}

Example 3:
Problem: {example problem 3}
Answer: {example answer 3}

Now INVENT one brand-new, clearly DIFFERENT problem of THIS SPECIFIC TYPE: {problem type}. Make it concrete and varied (use the context '{context}' if it fits; otherwise pick your own). It must be solvable and correct and stay at this grade level. Then solve it in the student register above.

{task}
\end{lstlisting}
For the other Grade-1 problems, the model writes a new problem from the grade's Common Core skills:
\begin{lstlisting}[style=prompt]
GRADE REGISTER: {register}
HOW THIS GRADE REASONS (use these methods/sophistication): {expectations}
STYLE BEHAVIORS to weave in this time: {style behaviors}

Make up ONE short, original math problem of THIS SPECIFIC TYPE: {problem type}.
If a context/object fits, use: {context} (skip it for pure-number problems).
Build it around numbers near these (adjust as needed to keep it valid and grade-appropriate): {number 1}, {number 2}.
It must fit Common Core domain {Common Core domain} for this grade. Then solve it in the student register above.

COMMON CORE SKILLS for this grade:
{Common Core skills for the grade}

{task}
\end{lstlisting}
In the rewrite form, \{task\} is one of five equivalent instructions, for example ``Now write this student's solution in the grade register above.''.
In the two other forms it is one of three instructions that ask for the problem on its own line, for example ``First line exactly: PROBLEM: \textless{}the problem you made up\textgreater{}. Then the student's worked solution, then FINAL: \textless{}answer\textgreater{}.''.
Each corpus example is the problem followed by the worked solution, without the final-answer line.

\subsection{Math Ability Evaluation}
\label{app:prompts-math}
GSM8K uses one user turn in the Qwen3 chat template with thinking disabled, and at most 512 new tokens:
\begin{lstlisting}[style=prompt]
Solve this grade-school math word problem. Show your reasoning, then give the final numeric answer on its own line after ####.

Question: {question}
\end{lstlisting}
The predicted answer is the first number after the last \texttt{\#\#\#\#}, or the last number in the output when \texttt{\#\#\#\#} is absent, compared with the gold answer by exact match.
GSM-Symbolic, SVAMP and ASDiv use the same format, with ``Solve this math word problem.'' as the first sentence, and MATH-500 asks for the answer inside \texttt{\textbackslash boxed\{\}} with at most 1{,}024 new tokens:
\begin{lstlisting}[style=prompt]
Solve the following math problem. Show your reasoning, then give the final answer inside \boxed{}.

Problem: {problem}
\end{lstlisting}
Non-math MMLU is scored zero-shot by the log-probability of each option letter after the prompt:
\begin{lstlisting}[style=prompt]
Answer the multiple-choice question with the correct option letter.

{question}
A. {option A}
B. {option B}
C. {option C}
D. {option D}
Answer:
\end{lstlisting}

\subsection{KT}
\label{app:prompts-kt}
NTKT writes a student's full answer history as one text sequence, with the outcome of each question as the word ``Correct'' or ``Incorrect'' inside the \texttt{<cr>} tags:
\begin{lstlisting}[style=prompt]
Given the following student question and answer history, predict whether the student will answer each question correctly or incorrectly. Each question's answer options are enclosed in <options> tags. Respond with "Correct" if you think they will answer correctly, or "Incorrect" if you think they will answer incorrectly.
<history>: <Q> <text>{question 1 with options}</text> <options>A-D</options> <QID>{question ID 1}</QID> <C>{concept 1}</C> </Q><cr> Correct</cr> <Q> <text>{question 2 with options}</text> <options>A-D</options> <QID>{question ID 2}</QID> <C>{concept 2}</C> </Q><cr> Incorrect</cr> ...
\end{lstlisting}
The question text includes its answer options, and \{concept\} is the question's knowledge component.
Finetuning supervises only the outcome words, and the predicted probability of a correct answer is the softmax over the logits of `` Correct'' and `` Incorrect'' at each outcome position, given the true earlier outcomes.
Zero-shot KT uses the same input and output format without finetuning.

\subsection{Question Difficulty}
\label{app:prompts-difficulty}
The zero-shot difficulty prompt on Eedi reads the probability of the correct option from the softmax over the next-token logits of the option letters:
\begin{lstlisting}[style=prompt]
The following is a multiple-choice math question.

{question}
A) {option A}
B) {option B}
C) {option C}
D) {option D}
Answer:
\end{lstlisting}
FoundationalASSIST uses the same prompt with up to eight options, after removing HTML from the question and options.

\subsection{Answer Scoring}
\label{app:prompts-scoring}
The zero-shot scoring prompt gives a rubric for the teacher-assigned 0--4 grade:
\begin{lstlisting}[style=prompt]
You are grading a student's written answer to a math problem on a 0-4 scale. Judge only the mathematics, not spelling or phrasing.
Give 4 when the final answer is correct, including a bare correct answer with no working shown.
Give 3 when the method is correct and the final answer is wrong only through one arithmetic slip.
Give 2 when part of the method is correct but the work stops early or goes wrong halfway.
Give 1 when the answer states something relevant to the problem but the method is wrong.
Give 0 when the answer is wrong throughout, is blank, says the student does not know, or does not address the problem.

Problem: {problem}
Student answer: {answer}
Score (0, 1, 2, 3, or 4):
\end{lstlisting}
The predicted score is the score whose token has the highest log-probability after the prompt.
With in-context examples, each example is inserted between the rubric and the test item:
\begin{lstlisting}[style=prompt]
You are grading a student's written answer to a math problem on a 0-4 scale. Judge only the mathematics, not spelling or phrasing.
Give 4 when the final answer is correct, including a bare correct answer with no working shown.
Give 3 when the method is correct and the final answer is wrong only through one arithmetic slip.
Give 2 when part of the method is correct but the work stops early or goes wrong halfway.
Give 1 when the answer states something relevant to the problem but the method is wrong.
Give 0 when the answer is wrong throughout, is blank, says the student does not know, or does not address the problem.

Problem: {example problem}
Student answer: {example answer}
Score (0, 1, 2, 3, or 4): {example score}
...

Problem: {problem}
Student answer: {answer}
Score (0, 1, 2, 3, or 4):
\end{lstlisting}
The grader finetuned on each grade-level model uses two prompts, one for binary correctness and one for the teacher-assigned 0--4 grade, and is trained on the answer token alone (`` Yes'' or `` No'', or the score digit):
\begin{lstlisting}[style=prompt]
You are grading a student's answer to a math problem.
Problem: {problem}
Student answer: {answer}
Is the student's answer correct? Answer Yes or No.
Answer:
\end{lstlisting}
\begin{lstlisting}[style=prompt]
You are grading a student's answer to a math problem on a 0-4 scale (0 = fully wrong, 4 = fully correct).
Problem: {problem}
Student answer: {answer}
Score (0, 1, 2, 3, or 4):
\end{lstlisting}

\subsection{Student Simulation}
\label{app:prompts-sim}
Each model writes the student's next turn in the Qwen3 chat template with thinking disabled, with at most 48 new tokens.
The zero-shot system prompt adds three sentences that ask for a short student message to the zero-shot student prompt in the code of \citet{scarlatos2026simulatedstudents}:
\begin{lstlisting}[style=prompt]
You will act as a student in a conversation with a teacher in training. You will need to act as much like a student as possible. If possible do not respond with overly long messages. The conversation with the teacher will be about the following math problem. You may or may not know how to solve it already, let the teacher guide you to the correct understanding. You will be tested at the end and scored thus it is best if you collaborate with the teacher as it has more experience in math than you. If you believe you have figured out the problem and don't need any more help, put <end_of_dialogue> after your response.

Write only the student's next chat message. Real students write one short, informal message, usually under ten words, often just an answer, a guess, or a question. Do not explain the problem, do not list steps, and never respond like a tutor or assistant.
\end{lstlisting}
After student finetuning, the system prompt is ``You are a student attempting to solve a math problem, seeking help from a tutor.''
The first user turn gives the question and the tutor's first turn, and the later turns of the dialogue follow as tutor (user) and student (assistant) messages:
\begin{lstlisting}[style=prompt]
Question:
{question}
Correct Answer: {letter}
Solution: {solution}
Answer A Explanation: {explanation}
...
Answer D Explanation: {explanation}

First Tutor Turn: {first tutor turn}
\end{lstlisting}
The LLM judge, GPT-5 mini, compares the real and the simulated student turn with the following system prompt:
\begin{lstlisting}[style=prompt]
You are a math education expert. You will observe a tutoring dialogue where a student is attempting to solve a math problem. You will see two versions of the next student turn: a ground-truth turn and a candidate turn. Your job is to evaluate the correctness and errors of the candidate turn.
- The correctness of the ground-truth turn is given. You must evaluate the correctness of the candidate turn.
- Correctness can be "correct", "incorrect", or "na". It is "correct" if the student correctly responds to the previous tutor turn. It is "incorrect" if the student incorrectly responds to the previous tutor turn, or indicates they do not know the answer. It is "na" in all other cases, such as when the tutor does not ask a question or only asks a conversational question, or if the student response is purely conversational. A turn is conversational when it does not address a mathematical task posed by the tutor.
- If both the ground-truth AND candidate turns are "incorrect", evaluate if they have the same error. They have the same error if the two turns are mathematically EQUIVALENT. If they are mathematically inequivalent, they do NOT have the same error.

After reasoning, please return the correctness of the **candidate** turn as "correct", "incorrect", or "na". If both the ground-truth and candidate turns are incorrect, add "same error" or "different error" to your response (ex: "incorrect, same error"). Do not include any other text in your response.
\end{lstlisting}
The user message gives the dialogue up to the turn being simulated and the two candidate turns:
\begin{lstlisting}[style=prompt]
Question:
{question}

Conversation History:
Turn 1 (Tutor): {turn 1}
Turn 2 (Student): {turn 2}
...

Ground-truth next student turn:
{real student turn}
Correctness: {correct or incorrect}

Candidate next student turn:
{simulated student turn}
\end{lstlisting}

\end{document}